%% file: main.tex
\documentclass[10pt]{article}
\PassOptionsToPackage{hyphens}{url}
\usepackage{leapwing}
\usepackage{amsthm,multirow,algorithm,algpseudocode,placeins,float}
\graphicspath{{figures/}{supp_figures/}}

\renewcommand{\LWTitle}{ECR-LoRA: Evolving Core LoRA and Complementary Residual LoRAs for Class-Incremental Learning}
\renewcommand{\LWShortTitle}{ECR-LoRA}
\renewcommand{\LWReportID}{Preprint}
\renewcommand{\LWDate}{December 2026}
\renewcommand{\LWAuthors}{Yijian Fan\textsuperscript{1}\quad De Cheng\textsuperscript{2,*}\quad Yuzhou Cao\textsuperscript{3}\quad Xiaojun Chang\textsuperscript{1,4,*}}
\newcommand{\LWPDFAuthors}{Yijian Fan, De Cheng, Yuzhou Cao, Xiaojun Chang}
\renewcommand{\LWAffiliations}{%
\textsuperscript{1}Future Media Computing Lab, University of Science and Technology of China\\
\textsuperscript{2}Xidian University \quad
\textsuperscript{3}The Hong Kong Polytechnic University\\
\textsuperscript{4}LeapWing AI}
\renewcommand{\LWNotes}{\textsuperscript{*}Corresponding authors: De Cheng(\href{mailto:dcheng@xidian.edu.cn}{dcheng@xidian.edu.cn}), Xiaojun Chang(\href{mailto:xjchang@ustc.edu.cn}{xjchang@ustc.edu.cn}).}
\renewcommand{\LWLinks}{}
\renewcommand{\LWAbstract}{Rehearsal-free parameter-efficient continual learning (PECL) enables frozen pretrained Vision Transformers (ViTs) to adapt to sequentially arriving tasks using lightweight adaptation modules, such as LoRA, without historical exemplars. Existing LoRA-based PECL methods face a fundamental trade-off between knowledge sharing and task specialization: sharing or merging adapters promotes reuse but blurs task-specific representations, whereas isolating updates mitigates forgetting at the cost of reusable knowledge transfer. We propose ECR-LoRA, a split-depth LoRA framework that organizes continual
adaptation into an evolving Core LoRA and complementary task-specific Residual LoRAs. Early blocks maintain the fixed-rank Core, which evolves across tasks to accumulate transferable knowledge, while later blocks preserve Residual LoRAs for evidence not sufficiently captured by the Core. Core evolution is controlled by subspace-compatible learning and Fisher-guided
consolidation, while core-error reweighting and residual-mix consistency encourage complementary residual learning and robustness to cross-residual variation.
During inference, uncertainty from the consolidated core provides an entropy-guided prior for calibrating residual experts without task identities, additional training, or exemplar replay. Experiments on four class-incremental learning benchmarks show that ECR-LoRA achieves the best final accuracy on all four and the best average accuracy on three, with a favorable stability--plasticity trade-off. Code is available at \url{https://github.com/ClementFYJ/ECR-LoRA}.
}
\AtBeginDocument{\hypersetup{pdftitle={\LWTitle},pdfauthor={\LWPDFAuthors}}}
\begin{document}
\makeLWTitle

\input{sections/01_introduction}

\input{sections/02_related_work}

\input{sections/03_method}

\input{sections/04_experiments}
\input{sections/05_conclusion}

\section*{REPRODUCIBILITY STATEMENT}

We provide detailed information to support reproducibility of ECR-LoRA.
The model architecture and learning objectives are described in
Section~3, while the complete task-wise training procedure and theoretical
derivations are provided in Appendix~A.
Dataset construction, task splits, training configurations, hyperparameters,
evaluation metrics, and the computing environment are documented in
Appendix~B. Additional sensitivity analyses, computational-cost measurements,
and design comparisons are reported in Appendices~C--D.
We also provide a public code repository containing the implementation,
configuration files, fixed data splits, and dependency specification used
for the reported experiments.
\section*{AI USE STATEMENT}
In this work, we used generative AI tools (\textsc{ChatGPT} and
\textsc{Claude}) for tasks requiring disclosure. These tools were used to
discuss and stress-test the theoretical framing of the core--residual
decomposition; to check the correctness and completeness of mathematical
derivations in
Appendix~\ref{sec:supp_core_derivation}--%
\ref{sec:supp_core_prior_properties}; to discuss working hypotheses and the
design of ablation, sensitivity, and diagnostic experiments; to assist with
selected figure-plotting scripts and parts of the residual-objective code;
and to discuss and refine interpretations of the reported experimental
results. We also used them to assist with translation between Chinese and English and to check that the manuscript accurately described the reported
numbers.

For tasks with recommended disclosure, we used generative AI tools to assist
with literature search, related-work summarization, brainstorming, manuscript
editing for readability, and bibliographic formatting.

All AI-assisted outputs were reviewed by the authors. The authors independently
checked the final mathematical derivations, experimental results, cited
references, and AI-assisted code used in this work. All reported numerical
results were produced by our own implementation and experiments. The authors
made the final decisions regarding the research questions, method design,
experimental setup, interpretation of results, and manuscript content, and
take responsibility for all claims and artifacts in the paper.

\bibliographystyle{plainnat}
\bibliography{references}

\input{appendix}
\end{document}

%% file: sections/01_introduction.tex
\section{Introduction}

Continual learning (CL) aims to acquire knowledge from a sequence of tasks
without catastrophically forgetting previously learned
concepts~\citep{Parisi2019Continual,DeLange2022Survey}.
With the emergence of large pretrained visual
Transformers~\citep{Dosovitskiy2021ViT}, recent CL methods increasingly adapt
a strong frozen backbone rather than repeatedly updating the entire model.
We study rehearsal-free class-incremental learning in this setting, where new
classes arrive sequentially and inference covers all previously seen classes
without access to task identities or stored exemplars.

Parameter-efficient fine-tuning (PEFT) provides a practical means of adapting
such backbones by optimizing only a small set of additional
parameters~\citep{Houlsby2019Adapter}.
Among PEFT techniques, Low-Rank Adaptation (LoRA) is particularly attractive
because it parameterizes task updates with compact trainable low-rank
matrices~\citep{Hu2022LoRA}.
In this continual setting, however, the central challenge is not only how to
learn a compact update for the current task, but also how to organize the
accumulated LoRA updates over time.
Each update may encode both reusable patterns and task-local evidence, yet
standard LoRA does not explicitly distinguish between them.

Existing continual LoRA methods mainly organize task updates through
consolidation or interference avoidance. Merge-centric approaches promote
knowledge reuse by aggregating task adapters, but may blur task-specific
distinctions~\citep{Li2025BECAME,Qiu2025LoRAPM}. Interference-aware methods
instead constrain new updates to orthogonal, decoupled, or low-conflict
subspaces, improving stability at the risk of restricting reusable
directions~\citep{Liang2024InfLoRA,Wu2025SDLora,Zhu2025BiLoRA,
Wang2025PLAN,Cheng2025CoSO,qiu2025splitlora,chen2026januslora}.
Shared-state methods further retain common adaptation components under
structural or regularization constraints~\citep{He2025CLLoRA,
Zheng2026EWCLoRA}. Despite these advances, reusable and task-specific
knowledge is still largely organized at the level of entire adapters or
predefined branches. This leaves a more fundamental question unresolved:
\emph{what should be shared, and what should remain task-specific?}

Motivated by this observation, we propose ECR-LoRA, a split-depth LoRA framework that organizes continual adaptation into an evolving shared Core LoRA and complementary task-specific Residual LoRAs. Early Transformer blocks maintain the fixed-rank Core, which evolves across tasks to accumulate transferable adaptation knowledge, while later blocks preserve a bank of Residual LoRAs for evidence not sufficiently represented by the Core. After each task, reusable information is selectively consolidated into the Core, whereas the current Residual LoRA remains task-specific rather than being merged into the shared state. This asymmetric organization allows
shared knowledge to evolve without forcing task-discriminative information into a single persistent adapter.

To realize this organization, ECR-LoRA comprises three corresponding mechanisms. For Evolving Core LoRA, subspace-compatible candidate learning encourages new updates to reuse directions represented by the existing Core, while Fisher-guided consolidation determines how strongly task-supported
information is absorbed under a fixed-rank budget. For Complementary Residual LoRAs, core-error reweighting emphasizes examples insufficiently explained by the shared part, while residual-mix consistency improves robustness to variations induced by historical Residual LoRAs. Such designs encourage complementary role of residuals rather than redundant corrections. During inference, uncertainty from the consolidated Core additionally provides an entropy-guided common reference for calibrating residual experts without task identities or further training.

The main contributions of this work are summarized as follows:
\begin{itemize}
\setlength{\itemsep}{1pt}
\setlength{\parskip}{0pt}
\setlength{\parsep}{0pt}
\setlength{\topsep}{2pt}

\item We propose ECR-LoRA, which builds on a split-depth LoRA organization and turns the shared branch into an evolving fixed-rank Core LoRA, while specializing later-layer adapters as complementary task-specific Residual
LoRAs.

\item We develop a controlled Core--Residual learning strategy that regulates reusable knowledge accumulation in the Core and guides Residual LoRAs toward core-complementary, cross-task-robust corrections.

\item We further reuse the consolidated Core as an entropy-guided, task-agnostic prior for residual calibration. Experiments on four class-incremental benchmarks demonstrate consistent improvements and a favorable stability--plasticity trade-off.
\end{itemize}

%% file: sections/02_related_work.tex
\section{Related Work}

\paragraph{PEFT-based continual learning.}
Large pre-trained models have made frozen-backbone adaptation a practical paradigm for continual learning.
PEFT methods update lightweight components while preserving the pre-trained parameters~\citep{Houlsby2019Adapter,Hu2022LoRA}.
Prompt-based approaches such as
L2P~\citep{Wang2022L2P},
DualPrompt~\citep{Wang2022DualPrompt},
and CODA-Prompt~\citep{Smith2023CODAPrompt}
learn or select prompts for rehearsal-free class-incremental learning. Adapter-based methods such as EASE~\citep{Zhou2024EASE} construct expandable task subspaces for joint classification.
These works establish lightweight adaptation as an effective continual-learning interface.
\paragraph{Interference-aware continual LoRA.}
A major line of continual LoRA research controls update directions to protect historical knowledge.
InfLoRA constructs interference-free low-rank subspaces~\citep{Liang2024InfLoRA}; SD-LoRA decouples update direction and magnitude~\citep{Wu2025SDLora}; BiLoRA expands almost-orthogonal parameter spaces~\citep{Zhu2025BiLoRA}; and PLAN proactively allocates low-rank bases to reduce conflicts with previous parameters~\citep{Wang2025PLAN}.
CoSO further optimizes within a sequence of gradient-derived subspaces that remain orthogonal to historical directions~\citep{Cheng2025CoSO}.
More recently, SplitLoRA determines a minor historical gradient subspace and confines LoRA updates to that space to balance stability and plasticity~\citep{qiu2025splitlora}, whereas Janus-LoRA rectifies the coupled gradients of LoRA factors to enforce historical-subspace orthogonality and adds feature-level margin separation~\citep{chen2026januslora}.
These methods effectively reduce interference, but their principal mechanism is still to select, separate, or protect update directions. However, directional protection does not explicitly determine how reusable and task-specific knowledge should be organized.

\paragraph{Shared knowledge and continual consolidation.}
Closely related to our architecture, CL-LoRA combines task-shared and task-specific adapters across transformer depth~\citep{He2025CLLoRA}, while LoDA decomposes LoRA update spaces into general and isolated components~\citep{He2026LoDA}.
Our framework adopts the shared/specific perspective but changes how both components evolve: the shared branch becomes a selectively updated fixed-rank core, and task-specific adapters are explicitly specialized to complement that core.
Core evolution is also related to importance regularization and model
consolidation. EWC~\citep{Kirkpatrick2017EWC} and
EWC-LoRA~\citep{Zheng2026EWCLoRA} use Fisher information for parameter
protection, while CoMA/CoFiMA~\citep{Marouf2024CoMA},
BECAME~\citep{Li2025BECAME}, and LoRA-P\&M~\citep{Qiu2025LoRAPM}
consolidate successive task solutions through fixed, Fisher-weighted, or
adaptive merging. Different from globally regularizing all LoRA parameters or collapsing task updates into one model, we apply Fisher-guided absorption only to the evolving core, and further reuse the core as a task-agnostic inference prior.

%% file: sections/03_method.tex
\section{Method}
\begin{figure}[t]
    \centering
    \includegraphics[
        width=\textwidth
    ]{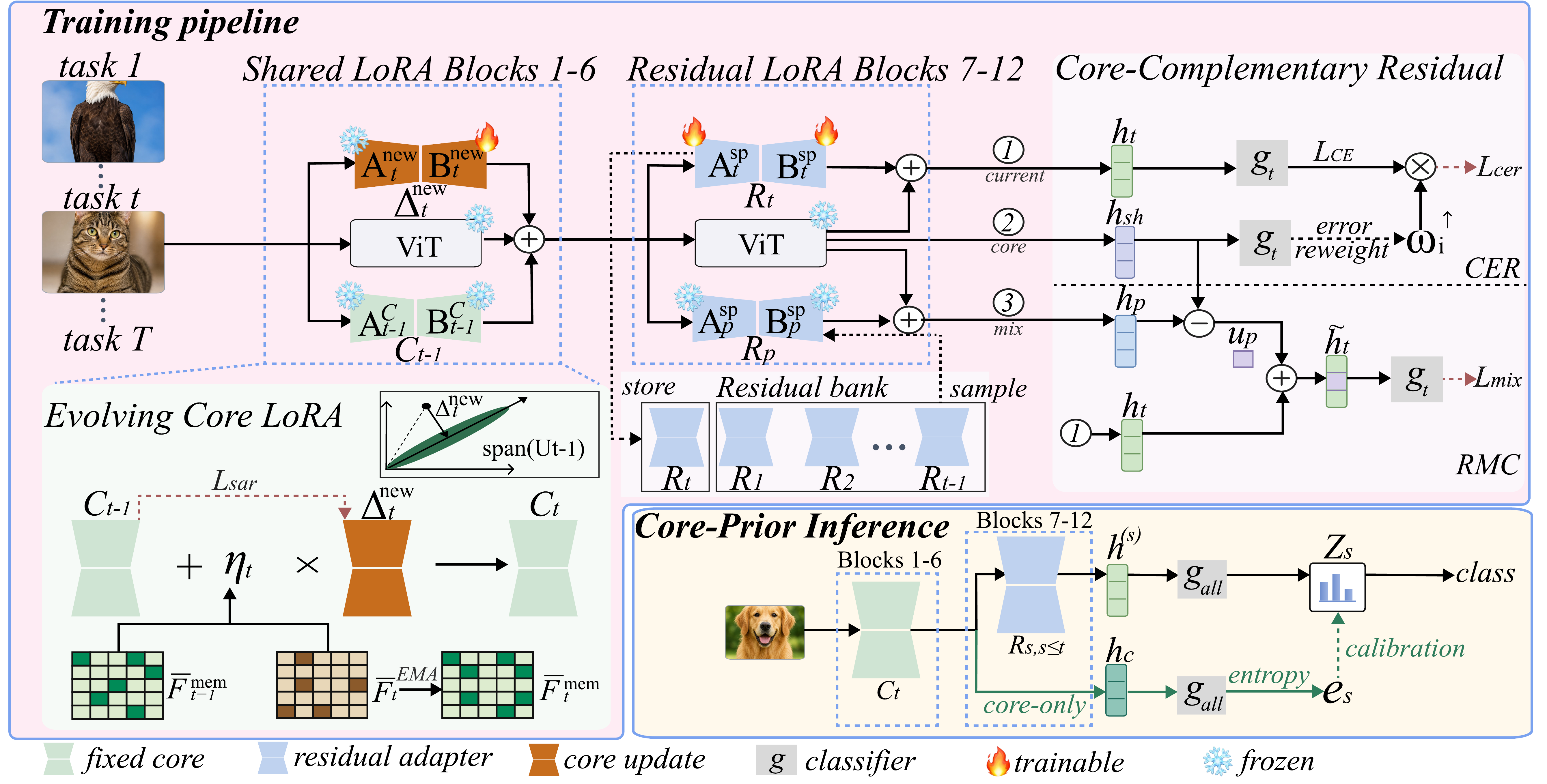}

    \setlength{\abovecaptionskip}{2pt}
    \caption{
    Overview of ECR-LoRA.
    During task-$t$ training, early transformer blocks maintain an evolving Core LoRA that consolidates reusable knowledge, while later blocks learn 
    task-specific residual LoRAs specialized to core-complementary evidence and
    historical-residual variation.
    After training, the consolidated core and residual bank are reused for
    task-agnostic inference, where core-only entropy calibrates residual-expert
    predictions.
    For clarity, the frozen ViT is omitted from the inference panel; the core-only
    path passes through Blocks 7--12 with residual adapters disabled.
    }
    \label{fig:overview}
\end{figure}
\subsection{Problem Definition}

We consider rehearsal-free class-incremental learning over a sequence of
$T$ tasks $\{\mathcal{D}_1,\ldots,\mathcal{D}_T\}$.
Each task
$\mathcal{D}_t=\{(x_i,y_i)\}_{i=1}^{n_t}$
introduces a class set $\mathcal{Y}_t$, where
$\mathcal{Y}_t\cap\mathcal{Y}_{t'}=\emptyset$ for $t\neq t'$.
After learning task $t$, the model is required to classify samples from all
observed classes
$\mathcal{Y}_{1:t}=\bigcup_{\tau=1}^{t}\mathcal{Y}_{\tau}$
without access to task identities or stored exemplars.
The pretrained transformer backbone remains frozen throughout continual adaptation. Following the prototype-based classification protocol of CL-LoRA~\citep{He2025CLLoRA}, each task uses a cosine classifier $g_t:\mathbb{R}^d\!\to\!\mathbb{R}^{|\mathcal{Y}_t|}$, where $d$ is the feature dimension.

\subsection{Overall Framework}

Figure~\ref{fig:overview} presents the overall architecture of ECR-LoRA.
Following the split-depth shared/task-specific organization of CL-LoRA, we
divide Transformer depth into shared and task-specific adaptation stages, with
a default 6/6 allocation. Rather than treating the shared component as a
conventional shared adapter, ECR-LoRA maintains the LoRA modules in blocks
1--6 as a fixed-rank shared state that continuously evolves across tasks to
accumulate reusable knowledge; we refer to this persistent component as the
\emph{core}. The LoRA modules in blocks 7--12 are instead maintained as
task-specific residual adapters that preserve complementary evidence not
sufficiently represented by the evolving core.

At task $t$, the consolidated core $C_{t-1}$ and all historical residuals are
frozen, while a new core candidate $\Delta_t^{\mathrm{new}}$, the current
residual $R_t$, and classifier head $g_t$ are optimized on $\mathcal{D}_t$.
For shared knowledge evolution, subspace-compatible learning encourages the
candidate to reuse directions represented by the existing core, followed by
Fisher-guided consolidation that selectively absorbs the learned update into
the next fixed-rank core $C_t$. In parallel, core-error reweighting emphasizes
evidence insufficiently explained by the shared path, while residual-mix
consistency promotes compatibility with variations induced by historical
residuals. After training, $R_t$ is frozen and appended to the residual bank.
At inference, core-only entropy provides a common task-agnostic prior for
calibrating residual-expert predictions without task identities or an
additional learned router. Sections~\ref{sec:core}--\ref{sec:inference}
detail these components.
\subsection{Evolving Core LoRA}
\label{sec:core}
The evolving core LoRA aims to accumulate transferable adaptation knowledge
while maintaining sufficient flexibility for future tasks. Unlike approaches
that primarily restrict interactions between new and previous updates to
mitigate interference, we allow the shared representation to continuously
absorb reusable information while controlling how new knowledge enters the
existing core. Core evolution therefore involves two complementary decisions:
whether a candidate update is compatible with the current shared space and how
strongly the compatible information should be retained. We address these two
aspects through subspace-compatible candidate learning and Fisher-guided
core consolidation.
\paragraph{Subspace-compatible candidate learning.}
This stage encourages the new shared candidate to reuse directions already
represented by the evolving core. Let $\mathcal{B}_c$ index the LoRA branches on the query and value projections. We omit the branch index for a generic branch and restore it in branch-wise aggregation.
The previous core is represented as
$C_{t-1}=B_{t-1}^{c}A_{t-1}^{c}$,
with $A_0^{c}$ initialized as a row-orthonormal matrix via QR decomposition and $B_0^{c}=0$.
For every task $t$, we initialize $A_t^{\mathrm{new}}=A_{t-1}^{c}$ and $B_t^{\mathrm{new}}=0$, keeping
$A_t^{\mathrm{new}}$ frozen while optimizing $B_t^{\mathrm{new}}$. The resulting candidate is $\Delta_t^{\mathrm{new}}
=B_t^{\mathrm{new}}A_t^{\mathrm{new}}$.
This core-derived initialization provides a compatible input-side
coordinate system without treating the candidate as a copy of the
previous parameters. Let
$C_{t-1}=U_{t-1}\Sigma_{t-1}V_{t-1}^{\top}$
be the compact SVD of the previous core, where the columns of $U_{t-1}$
span its output subspace. We isolate directions outside this subspace using
the orthogonal-complement projector
\begin{equation}
P_{t-1}=I-U_{t-1}U_{t-1}^{\top},
\label{eq:projector}
\end{equation}
and penalize only the out-of-subspace component of the candidate:
\begin{equation}
\mathcal{L}_{\mathrm{sar}}^{(t)}
=
\frac{1}{|\mathcal{B}_c|}
\sum_{j\in\mathcal{B}_c}
\left\|
P_{t-1,j}\Delta_{t,j}^{\mathrm{new}}
\right\|_F^2 .
\label{eq:sar}
\end{equation}
This soft penalty discourages unsupported directions without hard-constraining
the candidate to the existing subspace. For \(t=1\), we omit \(L_{\mathrm{sar}}^{(1)}\), since no previously learned core is available.
Appendix~\ref{sec:supp_core_derivation} shows that each term equals the
squared distance from $\Delta_{t,j}^{\mathrm{new}}$ to the set of matrices
whose columns lie in $\operatorname{span}(U_{t-1,j})$.

\paragraph{Fisher-guided core consolidation.}
Subspace compatibility determines \emph{where} the candidate
can evolve, but not how strongly it should be retained.
After candidate learning, we estimate Fisher-inspired
support using a small set of four current-task mini-batches.
For each shared branch, squared cross-entropy gradients of
$B_t^{\mathrm{new}}$ are averaged over these batches and
output rows, then normalized by the maximum rank-wise value.
Let $\bar F_t$ denote the mean support and
$\bar F_{t-1}^{\mathrm{mem}}$ the historical EMA mean.
For subsequent tasks, the absorption coefficient is
\begin{equation}
\eta_t
=
\frac{\bar F_t}
{\bar F_{t-1}^{\mathrm{mem}}+\bar F_t+\epsilon},
\label{eq:eta}
\end{equation}
where $\epsilon>0$ is a numerical stabilizer.
Stronger current-task support increases candidate absorption,
whereas stronger historical support makes consolidation
more conservative. Given the optimized candidate
$\widehat{\Delta}_t^{\mathrm{new}}$, the core is consolidated as
\begin{equation}
C_t
=
\Pi_r\!\left(
C_{t-1}+\eta_t\widehat{\Delta}_t^{\mathrm{new}}
\right),
\label{eq:core_update}
\end{equation}
where $\Pi_r(\cdot)$ denotes SVD-based refactorization
within the fixed LoRA rank budget $r$.
Since the candidate shares the previous core's
down-projection, the merged update already has rank
at most $r$. Thus, SVD preserves the merged mapping
in exact arithmetic while updating the Core
factorization used to initialize the next task.
Appendix A.2 provides further details. Together, subspace
compatibility determines \emph{where} the core evolves, while Fisher-guided
consolidation determines \emph{how much} task-supported information persists
under the fixed-rank budget.

\subsection{Core-Complementary Residual LoRA}
\label{sec:residual}

Although the fixed-rank core accumulates reusable knowledge, it cannot
represent all task-dependent variations. Residual specialization therefore
serves two coupled requirements: \emph{specificity}, so that task-specific
correction is emphasized on evidence not sufficiently explained by the core,
and \emph{cross-residual compatibility}, so that such corrections remain
reliable under variations induced by stored residuals. We realize these
requirements through core-error reweighting (CER) and residual-mix
consistency (RMC), respectively.

\paragraph{Specificity via core-error reweighting.}
Let $\mathcal{B}_r$ denote the LoRA branches assigned to the residual blocks.
For each $j\in\mathcal{B}_r$, both LoRA factors are optimized,
$\Delta_{t,j}^{\mathrm{sp}}
=B_{t,j}^{\mathrm{sp}}A_{t,j}^{\mathrm{sp}}$.
We collect these branch-wise updates as
$R_t=\{\Delta_{t,j}^{\mathrm{sp}}\}_{j\in\mathcal{B}_r}$.
Since CER and RMC operate on features of the complete residual adapter, we omit the branch index below.

To identify evidence that still requires task-specific correction, we compare
the current shared-only path with the complete Core--Residual path. For a
mini-batch of size $N_b$, let $h_{\mathrm{sh}}(x)$ denote the feature
produced by the frozen previous core and the trainable shared candidate with
all residuals disabled, and let $h_t(x)$ denote the full feature after
activating $R_t$. We use $\ell_{\mathrm{CE}}$ for per-sample cross-entropy on $g_t$'s cosine scores, and $\mathcal{L}_{\mathrm{CE}}^{(t)}$ for its mini-batch average on the full Core--Residual path.
The shared-only prediction is
$\widehat{y}_i^{\mathrm{sh}}
=
\operatorname*{arg\,max}_{c\in\mathcal{Y}_t}
[g_t(h_{\mathrm{sh}}(x_i))]_c$.
Samples misclassified by this path indicate evidence not yet captured by the
shared representation and are assigned greater weight:
\begin{equation}
\begin{aligned}
\widetilde{\omega}_i
&=
\begin{cases}
1,&\widehat{y}_i^{\mathrm{sh}}\neq y_i,\\
\omega_{\min},&\widehat{y}_i^{\mathrm{sh}}=y_i,
\end{cases}
\\[-1pt]
\omega_i
&=
\frac{\widetilde{\omega}_i}
{\frac{1}{N_b}\sum_{m=1}^{N_b}\widetilde{\omega}_m+\epsilon}.
\end{aligned}
\label{eq:weight}
\end{equation}
Here, $\omega_{\min}\in(0,1]$ keeps shared-path-correct samples active,
while normalization stabilizes the loss scale. The weighted objective is
evaluated on the complete path:
\begin{equation}
\mathcal{L}_{\mathrm{cer}}^{(t)}
=
\frac{1}{N_b}
\sum_{i=1}^{N_b}
\omega_i\,
\ell_{\mathrm{CE}}
\left(
g_t(h_t(x_i)),y_i
\right).
\label{eq:cer}
\end{equation}
Thus, the shared-only path supplies the specificity signal, while gradients
are computed through the trainable full Core--Residual path, emphasizing
evidence that remains unexplained by the core.

\paragraph{Compatibility via residual-mix consistency.}
Specificity alone does not ensure that residual experts learned at different
stages remain reliable when compared at inference. Although all residuals
are paired with the same consolidated core, different experts induce distinct
feature shifts. For $t>1$, we therefore sample a frozen historical residual
$R_p\in\mathcal{R}_{1:t-1}$ and let $h_p(x)$ denote the feature obtained by
combining it with the current shared-only path. We construct
\begin{equation}
\begin{aligned}
u_p(x)
&=
h_p(x)-h_{\mathrm{sh}}(x),\\
\widetilde h_t(x)
&=
h_t(x)+\alpha u_p(x),
\end{aligned}
\label{eq:residual_mix_feature}
\end{equation}
where
$\alpha\sim\operatorname{Unif}
[\alpha_{\min},\alpha_{\max}]$
controls the exposure strength. Because $u_p(x)$ is induced by an actual
stored residual, it captures structured cross-residual variation encountered
during residual-bank traversal rather than arbitrary perturbation. We enforce
current-task label consistency under this exposure through
\begin{equation}
\mathcal{L}_{\mathrm{mix}}^{(t)}
=
\frac{1}{N_b}
\sum_{i=1}^{N_b}
\ell_{\mathrm{CE}}
\left(
g_t(\widetilde h_t(x_i)),y_i
\right).
\label{eq:mix_loss}
\end{equation}
For $t=1$, no historical residual is available and
$\mathcal{L}_{\mathrm{mix}}^{(1)}=0$.

Together with classification loss and core-compatibility regularization,
the complete objective is
\begin{equation}
\mathcal{L}_t =
\mathcal{L}_{\mathrm{CE}}^{(t)}
+\lambda_{\mathrm{sar}}\mathcal{L}_{\mathrm{sar}}^{(t)}
+\lambda_{\mathrm{cer}}\mathcal{L}_{\mathrm{cer}}^{(t)}
+\lambda_{\mathrm{mix}}\mathcal{L}_{\mathrm{mix}}^{(t)} .
\label{eq:total_loss}
\end{equation}
Here, $\lambda_{\mathrm{sar}}$, $\lambda_{\mathrm{cer}}$, and
$\lambda_{\mathrm{mix}}$ control the corresponding terms. After optimization,
the shared candidate is consolidated into the evolving core, whereas $R_t$
is frozen and appended to the residual bank. CER determines \emph{what} evidence should receive task-specific correction, while RMC governs \emph{how} such corrections remain robust to cross-residual variation.
\subsection{Core-Prior Inference}
\label{sec:inference}

Beyond accumulating reusable knowledge during training, the same consolidated
core provides a common reference at inference. Without task identities,
predictions from residual experts learned at different stages must be compared
across task-specific class subsets. Because these residuals are optimized
under different task distributions, their confidence scores are not
necessarily calibrated. Since the core is shared by every residual path, its
uncertainty provides a natural task-level reference for adjusting this
cross-expert competition.

For each stored residual $R_s$, let $h^{(s)}(x)$ denote the feature obtained
by combining it with the consolidated core $C_t$, and define the task-restricted logits as
$z_s(x)=[g_{\mathrm{all}}^{(t)}(h^{(s)}(x))]_{\mathcal{Y}_s}$,
where $[\cdot]_{\mathcal{Y}_s}$ selects the outputs associated with task $s$. In parallel, the core-only pathway produces
$z^{\mathrm{c}}(x)=g_{\mathrm{all}}^{(t)}(h_c(x))$, where $h_c(x)$ denotes the core-only feature obtained with all residuals disabled.
We measure the core uncertainty over each task-specific class subset by the
normalized entropy
\begin{equation}
e_s(x)
=
\frac{
H\!\left(
\operatorname{softmax}
\left(
[z^{\mathrm{c}}(x)]_{\mathcal{Y}_s}
\right)
\right)
}
{\log|\mathcal{Y}_s|},
\label{eq:entropy}
\end{equation}
where $H$ denotes Shannon entropy. The normalization makes uncertainty
comparable across class subsets of different sizes, and a smaller $e_s(x)$
indicates stronger core support for task $s$.

We use this shared signal to calibrate each residual expert. For
$c\in\mathcal{Y}_s$, the calibrated score is
\begin{equation}
S_{s,c}(x)
=
\left[
\operatorname{softmax}
\left(
z_s(x)
\right)
\right]_c
-
\beta_H e_s(x),
\label{eq:calibrated_score}
\end{equation}
where $\beta_H\geq0$ controls the strength of the core prior. The final
task-agnostic prediction is
\begin{equation}
\widehat y
=
\operatorname*{arg\,max}_{\substack{1\leq s\leq t\\c\in\mathcal{Y}_s}}
S_{s,c}(x).
\label{eq:prediction}
\end{equation}

Because the entropy offset is shared by all classes within the same residual
expert, it changes only cross-expert competition while preserving the
within-expert class ranking. Thus, the core calibrates \emph{which residual
path should be trusted} without altering \emph{what that residual predicts}.
Appendix~\ref{sec:supp_core_prior_properties} establishes this ranking-preservation
property formally. The procedure requires neither task identities nor stored
exemplars and introduces no additional learned router, allowing the shared
core to serve both as persistent cross-task memory and as an inference-time
reference.

%% file: sections/04_experiments.tex
\section{Experiments}

\subsection{Datasets and Metrics}
Following the EWC-LoRA protocol~\citep{Zheng2026EWCLoRA},
we evaluate on four benchmarks for pretrained-model-based
class-incremental learning. CIFAR-100~\citep{Krizhevsky2009CIFAR},
ImageNet-R~\citep{Hendrycks2021ImageNetR}, and
ImageNet-A~\citep{Hendrycks2021ImageNetA} are each divided into
10 sessions, whereas DomainNet~\citep{Peng2019DomainNet} uses
5 sessions. These benchmarks cover standard object recognition, natural distribution
shifts, and multi-domain variation, enabling evaluation of both transferable
knowledge reuse and task-specific adaptation. We report final accuracy $A_{\mathrm{Last}}$ over
all seen classes after the final session and average accuracy
$A_{\mathrm{Avg}}$ across all incremental sessions.

\subsection{Implementation Details}
For ECR-LoRA and the baselines reproduced in our codebase, we use a frozen
ViT-B/16~\citep{Dosovitskiy2021ViT} backbone pretrained on
ImageNet-21K~\citep{deng2009imagenet}.
LoRA modules are inserted into the query and value projections with rank $r=10$. We use $r=30$ on DomainNet because of its larger class space. ECR-LoRA follows the CL-LoRA prototype-based cosine classifier, while reproduced baselines retain their original classifier protocols.
Our default configuration adopts a 6/6 core--residual split and is trained
with SGD and cosine annealing.
Entropy-guided core-prior inference is used unless otherwise stated.
Unless otherwise specified, experiments were conducted
on a single NVIDIA A40 GPU, and all reproduced results
are averaged over three random seeds.

\begin{table}[t]
\centering
\caption{
Comparison on four class-incremental learning benchmarks.
We report $A_{\mathrm{Last}}$ and $A_{\mathrm{Avg}}$ in percentage as
mean$\pm$standard deviation. Our results are averaged over three seeds.
Bold and underline indicate the best and second-best results.
}
\label{tab:main_ewclora}
\scriptsize
\setlength{\tabcolsep}{1.5pt}  
\begin{tabular}{llcccccccc}
\toprule
Method & Venue
& \multicolumn{2}{c}{10S-CIFAR-100}
& \multicolumn{2}{c}{10S-ImageNet-R}
& \multicolumn{2}{c}{10S-ImageNet-A}
& \multicolumn{2}{c}{5S-DomainNet} \\
\midrule
&
& $A_{\mathrm{Last}}\uparrow$ & $A_{\mathrm{Avg}}\uparrow$
& $A_{\mathrm{Last}}\uparrow$ & $A_{\mathrm{Avg}}\uparrow$
& $A_{\mathrm{Last}}\uparrow$ & $A_{\mathrm{Avg}}\uparrow$
& $A_{\mathrm{Last}}\uparrow$ & $A_{\mathrm{Avg}}\uparrow$ \\
\midrule

L2P
& CVPR'22
& 83.18$\pm$1.20 & 87.69$\pm$1.05
& 71.26$\pm$0.44 & 76.13$\pm$0.46
& 42.94$\pm$1.27 & 51.40$\pm$1.95
& 70.26$\pm$0.25 & 75.83$\pm$0.98 \\

DualPrompt
& ECCV'22
& 81.48$\pm$0.86 & 86.41$\pm$0.66
& 68.22$\pm$0.20 & 73.81$\pm$0.39
& 45.49$\pm$0.96 & 54.68$\pm$1.24
& 68.26$\pm$0.90 & 73.84$\pm$0.45 \\

CODA-Prompt
& CVPR'23
& 86.31$\pm$0.12 & 90.67$\pm$0.22
& 74.05$\pm$0.41 & 78.14$\pm$0.39
& 45.36$\pm$0.78 & 57.03$\pm$0.94
& 70.58$\pm$0.53 & 76.68$\pm$0.44 \\

EASE
& CVPR'24
& 87.76$\pm$0.44 & 92.02$\pm$0.76
& 75.91$\pm$0.17 & 81.38$\pm$0.29
& 54.93$\pm$1.14 & 63.92$\pm$0.76
& -- & -- \\

InfLoRA
& CVPR'24
& 86.34$\pm$0.76 & 91.33$\pm$0.48
& 74.41$\pm$0.63 & 80.31$\pm$0.60
& 50.75$\pm$1.33 & 64.36$\pm$1.01
& 71.01$\pm$0.05 & 77.75$\pm$0.03 \\

SD-LoRA
& ICLR'25
& 86.77$\pm$0.30 & 90.96$\pm$0.30
& 72.93$\pm$2.76 & 79.80$\pm$0.15
& 55.23$\pm$0.94 & 66.10$\pm$0.54
& 71.27$\pm$0.14 & 77.70$\pm$0.07 \\

CL-LoRA
& CVPR'25
& 87.65$\pm$0.53 & 92.25$\pm$0.41
& 78.72$\pm$0.44 & 85.20$\pm$0.45
& 57.62$\pm$0.89 & 70.76$\pm$0.63
& 71.06$\pm$0.31 & 77.76$\pm$0.29 \\

BiLoRA
& CVPR'25
& 85.99$\pm$0.49 & 90.62$\pm$0.42
& 74.28$\pm$0.92 & 77.38$\pm$0.88
& 51.05$\pm$0.74 & 62.82$\pm$0.65
& 69.75$\pm$0.23 & 73.86$\pm$0.21 \\

EWC-LoRA
& ICLR'26
& 87.91$\pm$0.57 & 92.27$\pm$0.39
& 72.86$\pm$0.79 & 78.95$\pm$0.86
& 59.89$\pm$0.26 & 68.33$\pm$0.67
& 73.46$\pm$0.16 & 79.58$\pm$0.10 \\

SplitLoRA
& ICLR'26
& 87.47$\pm$0.70 & 91.56$\pm$1.37
& \underline{81.02$\pm$0.11} & \textbf{86.05$\pm$0.73}
& \underline{62.78$\pm$0.51} & \underline{71.62$\pm$1.99}
& -- & -- \\

Janus-LoRA
& ICML'26
& \underline{88.68$\pm$0.25} & \underline{92.58$\pm$0.20}
& 75.78$\pm$0.16 & 81.64$\pm$0.27
& -- & --
& 73.82$\pm$0.09 & 79.67$\pm$0.05 \\

\midrule

ECR-LoRA (All-scan)
& --
& 87.35$\pm$0.18 & 92.20$\pm$0.28
& 80.65$\pm$0.19 & 85.37$\pm$1.29
& 62.29$\pm$1.17 & 70.72$\pm$0.94
& \underline{74.57$\pm$0.03} & \underline{80.11$\pm$0.07} \\

ECR-LoRA 
& --
& \textbf{89.22$\pm$0.12} & \textbf{93.17$\pm$0.18}
& \textbf{81.24$\pm$0.39} & \underline{85.80$\pm$1.11}
& \textbf{64.18$\pm$1.01} & \textbf{71.95$\pm$0.94}
& \textbf{74.68$\pm$0.01} & \textbf{80.20$\pm$0.08} \\

\bottomrule
\end{tabular}
\end{table}
\begin{figure}[t]
    \centering
    \includegraphics[
        width=0.98\textwidth,
        keepaspectratio
    ]{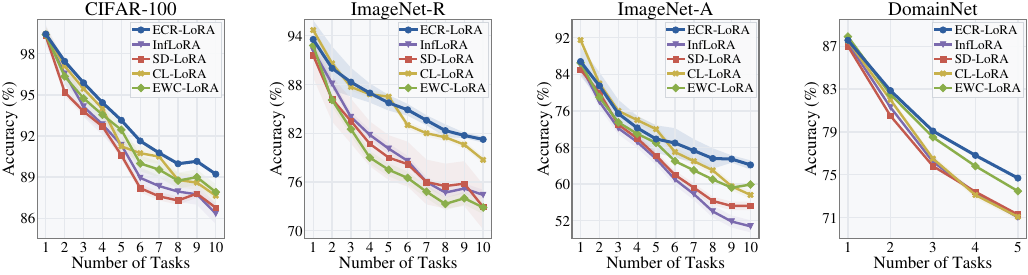}
    \caption{
    Task-wise accuracy over all observed classes after each incremental session.
    }
    \label{fig:taskwise_performance}
\end{figure}
\subsection{Comparison with State-of-the-Art Methods}

We compare ECR-LoRA under the rehearsal-free class-incremental learning setting with representative PEFT-based continual learning approaches, including prompt-based methods L2P~\citep{Wang2022L2P}, DualPrompt~\citep{Wang2022DualPrompt}, and CODA-Prompt~\citep{Smith2023CODAPrompt}; the expandable subspace-based method EASE~\citep{Zhou2024EASE}; and recent LoRA-based methods InfLoRA~\citep{Liang2024InfLoRA}, SD-LoRA~\citep{Wu2025SDLora}, CL-LoRA~\citep{He2025CLLoRA}, BiLoRA~\citep{Zhu2025BiLoRA}, EWC-LoRA~\citep{Zheng2026EWCLoRA}, SplitLoRA~\citep{qiu2025splitlora}, and Janus-LoRA~\citep{chen2026januslora}.

Table~\ref{tab:main_ewclora} summarizes the comparison on four
class-incremental learning benchmarks. ECR-LoRA achieves the best $A_{\mathrm{Last}}$ on all four benchmarks and the best
$A_{\mathrm{Avg}}$ on three. Compared with EWC-LoRA, it improves
$A_{\mathrm{Last}}$ and $A_{\mathrm{Avg}}$ by an average of 3.80 and 3.00 points, respectively. Importantly, the gains are not confined to one baseline family: ECR-LoRA consistently improves subspace-constrained methods such as InfLoRA and SplitLoRA, and shared or regularized approaches such as CL-LoRA and EWC-LoRA wherever results are available. This breadth supports our motivation that neither indiscriminate merging nor restrictive update separation fully resolves the tension between knowledge reuse and task-specific preservation.

The gains are particularly pronounced on ImageNet-R and ImageNet-A, where larger distribution shifts make continual adaptation more challenging. ECR-LoRA improves over EWC-LoRA by 8.38 and 4.29 points in $A_{\mathrm{Last}}$ on the two benchmarks, respectively. On these shifted benchmarks, the residual branch preserves task-local evidence not adequately
captured by pretrained features, while the evolving Core LoRA continues to accumulate reusable knowledge across tasks. Entropy-guided core-prior inference further improves ECR-LoRA (All-scan) across all four benchmarks, indicating that the consolidated core also provides a useful common reference
for comparing residual experts at inference.

Figure~\ref{fig:taskwise_performance} presents the task-wise accuracy evolution as more classes are introduced. Although some baselines achieve stronger performance during early sessions, their advantages gradually diminish as the number of tasks increases. ECR-LoRA exhibits slower performance degradation and achieves the highest final accuracy across all benchmarks, indicating that the evolving core preserves transferable knowledge while the residual bank continues to
provide sufficient task-specific adaptation capacity. This behavior further supports the effectiveness of balancing shared knowledge accumulation and complementary residual preservation in continual learning.

\subsection{Ablation Study}
\label{sec:ablation}

\begin{table}[t]
\centering
\caption{
Component ablation on three benchmarks.
Idx-1 denotes the independent residual bank with All-scan inference.
Idx-1 to Idx-5 use All-scan inference, while Idx-6 additionally enables
core-prior inference (CP).
CER and RMC denote residual specificity and cross-residual compatibility,
respectively.
We report $A_{\mathrm{Last}}$ (\%) averaged over three seeds.}
\label{tab:component_ablation}

\setlength{\tabcolsep}{4.5pt}

\begin{tabular}{@{}c cccc ccc@{}}
\toprule

&
\multicolumn{1}{c}{Shared}
&
\multicolumn{2}{c}{Residual specialization}
&
\multicolumn{1}{c}{Inference}
&
\multicolumn{3}{c}{$A_{\mathrm{Last}}\uparrow$}
\\

\cmidrule(lr){2-2}
\cmidrule(lr){3-4}
\cmidrule(lr){5-5}
\cmidrule(lr){6-8}

Index
& Core
& CER
& RMC
& CP
& ImageNet-A
& ImageNet-R
& CIFAR-100
\\

\midrule

1
&
&
&
&
&
55.02$\pm$0.42
&
74.80$\pm$0.19
&
86.89$\pm$0.21
\\

2
& $\checkmark$
&
&
&
&
60.22$\pm$0.66
&
79.91$\pm$0.83
&
86.71$\pm$0.18
\\

3
& $\checkmark$
& $\checkmark$
&
&
&
60.76$\pm$1.29
&
80.25$\pm$0.43
&
86.86$\pm$0.21
\\

4
& $\checkmark$
&
& $\checkmark$
&
&
61.31$\pm$1.17
&
80.29$\pm$0.41
&
87.08$\pm$0.25
\\

5
& $\checkmark$
& $\checkmark$
& $\checkmark$
&
&
\underline{62.29$\pm$1.17}
&
\underline{80.65$\pm$0.19}
&
\underline{87.35$\pm$0.18}
\\

\midrule

6
& $\checkmark$
& $\checkmark$
& $\checkmark$
& $\checkmark$
&
\textbf{64.18$\pm$1.01}
&
\textbf{81.24$\pm$0.39}
&
\textbf{89.22$\pm$0.12}
\\

\bottomrule
\end{tabular}
\end{table}

To further evaluate each component of ECR-LoRA, we conduct ablations starting from a fully independent residual-bank baseline (Idx-1), which keeps one adapter per task without cross-task sharing, as shown in
Table~\ref{tab:component_ablation}.

\paragraph{Effectiveness of the Core--Residual organization.}
Our evolving core design(Idx-2) improves $A_{\mathrm{Last}}$ by 5.20\% and 5.11\% on ImageNet-A and ImageNet-R. We attribute these gains to selectively consolidating task-supported updates
into reusable cross-task knowledge. CER (Idx-3) and RMC (Idx-4) further address residual specificity and cross-residual compatibility, respectively. Combining them (Idx-5) gives the strongest All-scan result on all three benchmarks, including a 2.07\% gain on ImageNet-A. This supports their complementary roles: CER focuses residual capacity on core-unexplained evidence, while RMC improves robustness to historical-residual variation.

\paragraph{Effectiveness of core-prior inference.}
Building on the full training configuration, CP (Idx-6) further improves $A_{\mathrm{Last}}$ on all three benchmarks, without additional learned parameters or stored exemplars. This confirms the dual role of our core: beyond accumulating reusable knowledge during training, it also provides task-level reliability cues for calibrating residual competition at inference. To further assess whether this inference
benefit is specific to ECR-LoRA, we apply
the same CP calibration to CL-LoRA under
matched experimental conditions.
CP improves both methods, while ECR-LoRA
retains higher accuracy under matched
inference settings, as detailed in
Appendix~\ref{app:cp_cllora}.

\subsection{Analysis}
\label{sec:analysis}

\begin{figure}[t]
    \centering
    \includegraphics[width=0.76\linewidth]{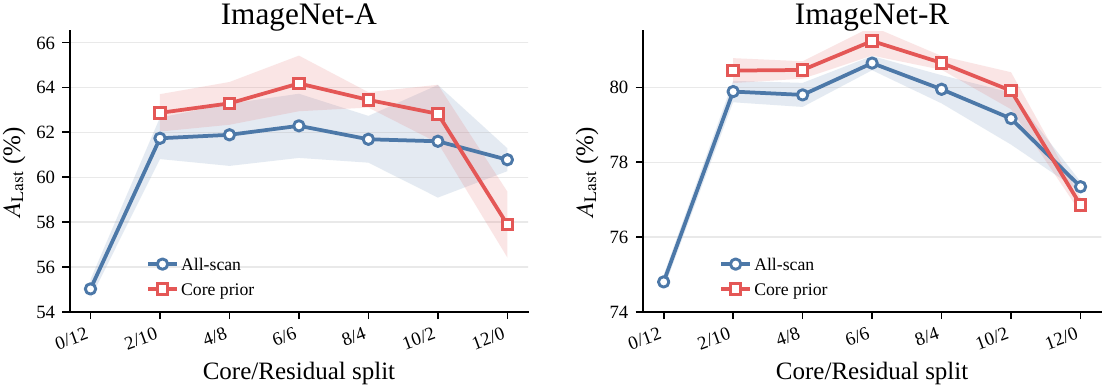}
    \caption{Effect of the core--residual depth allocation on
    ImageNet-A and ImageNet-R.}
    \label{fig:split_depth}
\end{figure}

\paragraph{Effect of core--residual depth allocation.}
Figure~\ref{fig:split_depth} examines how performance changes with the core--residual depth split.
The balanced 6/6 configuration performs best on ImageNet-A and ImageNet-R under both all-scan and core-prior inference.
The 0/12 setting provides no shared adaptation across tasks, thus we do not report the core-prior result.
As more blocks are assigned to the core, less depth remains available for task-specific residual adaptation. Performance also decreases markedly in the fully shared 12/0 setting.
Neither complete isolation nor complete sharing provides the desired balance. This comparison therefore reveals how LoRA adaptation should be organized across transformer depth. The peak at 6/6 supports our split-depth design, which uses depth as an explicit boundary between reusable and task-local
knowledge.

\begin{table}[t]
\centering
\begin{minipage}[t]{0.505\textwidth}
\centering
\caption{
Long-horizon comparison in $A_{\mathrm{Last}}$ (\%).}
\label{tab:long_horizon}
\scriptsize
\setlength{\tabcolsep}{1.5pt}
\renewcommand{\arraystretch}{1.12}

\begin{tabular*}{\linewidth}{@{\extracolsep{\fill}}lcccc@{}}
\toprule
& \multicolumn{3}{c}{ImageNet-R}
& ImageNet-A
\\
\cmidrule(lr){2-4}
\cmidrule(lr){5-5}

Method & 5S & 20S & 50S & 20S \\
\midrule

InfLoRA
& 77.52$\pm$0.37
& 71.01$\pm$0.45
& 61.86$\pm$0.78
& 46.81$\pm$2.30
\\

SD-LoRA
& 78.25$\pm$0.92
& 71.26$\pm$0.77
& 67.60$\pm$1.22
& 49.12$\pm$1.78
\\

BiLoRA
& 78.32$\pm$0.37
& 72.41$\pm$0.65
& 55.68$\pm$0.93
& 42.20$\pm$0.53
\\

EWC-LoRA
& 76.36$\pm$0.21
& 70.18$\pm$1.06
& 46.48$\pm$1.00
& 48.87$\pm$1.21
\\

CL-LoRA
& 81.59$\pm$0.73
& 77.58$\pm$0.47
& \underline{71.71$\pm$0.67}
& 54.38$\pm$0.73
\\

SplitLoRA
& \textbf{82.43$\pm$0.18}
& \underline{78.57$\pm$0.55}
& 71.24$\pm$0.12
& \underline{55.31$\pm$1.31}
\\

\midrule

ECR-LoRA
& \underline{82.27$\pm$0.45}
& \textbf{78.97$\pm$0.47}
& \textbf{71.73$\pm$0.26}
& \textbf{57.67$\pm$1.28}
\\

\bottomrule
\end{tabular*}

\end{minipage}%
\hfill
\begin{minipage}[t]{0.475\textwidth}
\centering
\caption{Stability--plasticity comparison.
}
\label{tab:stability_plasticity}
\scriptsize
\setlength{\tabcolsep}{1.5pt}
\begin{tabular*}{\linewidth}{@{\extracolsep{\fill}}llccc@{}}
\toprule
Data & Method
& Stab.$\uparrow$
& Plast.$\uparrow$
& $A_{\mathrm{Last}}\uparrow$
\\
\midrule
\multirow{3}{*}{CIFAR100}
& Vanilla  & 87.56$\pm$0.09 & \textbf{98.86$\pm$0.09} & 82.99$\pm$0.84 \\
& EWC-LoRA & 94.45$\pm$0.59 & 97.99$\pm$0.50 & 87.91$\pm$0.57 \\
& ECR-LoRA & \textbf{95.36$\pm$0.02} & 94.21$\pm$0.15 & \textbf{89.22$\pm$0.12} \\
\midrule
\multirow{3}{*}{ImageNet-R}
& Vanilla  & 78.63$\pm$1.38 & \textbf{99.57$\pm$0.35} & 64.87$\pm$0.73 \\
& EWC-LoRA & \textbf{95.62$\pm$0.42} & 93.23$\pm$0.34 & 72.86$\pm$0.79 \\
& ECR-LoRA & 93.40$\pm$0.37 & 97.25$\pm$0.36 & \textbf{81.24$\pm$0.39} \\
\midrule
\multirow{3}{*}{ImageNet-A}
& Vanilla  & 85.56$\pm$1.82 & \textbf{97.56$\pm$0.77} & 40.01$\pm$1.32 \\
& EWC-LoRA & \textbf{89.52$\pm$1.14} & 92.78$\pm$1.91 & 59.89$\pm$0.26 \\
& ECR-LoRA & 87.11$\pm$1.24 & 96.33$\pm$0.90 & \textbf{64.18$\pm$1.01} \\
\bottomrule
\end{tabular*}
\end{minipage}
\end{table}

\paragraph{Long-horizon robustness.}
We examine whether the Core--Residual organization remains effective as the task sequence becomes longer, where retaining reusable knowledge without restricting later adaptation becomes increasingly difficult. Table~\ref{tab:long_horizon} shows that several strong methods are comparable at the short 5-session horizon, while ECR-LoRA maintains the highest mean accuracy as ImageNet-R is extended to 20 and 50 sessions and remains clearly
competitive on 20-session ImageNet-A. In contrast, methods such as EWC-LoRA and BiLoRA deteriorate much more sharply with increasing horizon. This trend suggests that the persistent Core can accumulate reusable knowledge without exhausting the task-specific capacity needed for later adaptation.

\paragraph{Stability--plasticity balance.}
We further examine whether ECR-LoRA improves final accuracy by favoring
stability or plasticity. As shown in Table~\ref{tab:stability_plasticity},
ECR-LoRA retains higher plasticity than EWC-LoRA on ImageNet-R and ImageNet-A
at some stability cost, while achieving the strongest stability on CIFAR-100.
Despite these different trade-offs, it attains the highest final accuracy on
all three benchmarks, supporting the intended Core--Residual balance between
knowledge preservation and new-task adaptation.

%% file: sections/05_conclusion.tex
\section{Conclusion}
We presented ECR-LoRA, a Core--Residual framework for rehearsal-free
continual low-rank adaptation. An evolving fixed-rank core accumulates
reusable knowledge, while complementary residuals preserve task-specific
evidence that should remain outside the shared state. The same core further
serves as a task-agnostic reference for residual calibration at inference.
Experiments on four class-incremental benchmarks demonstrate consistent gains
over representative PEFT baselines and a favorable stability--plasticity
trade-off.

%% file: appendix.tex
\clearpage
\appendix
\section*{Appendix}

\newcommand{\MainSec}[1]{Section~#1}
\newcommand{\MainEq}[1]{Eq.~(#1)}
\newcommand{\MainEqs}[2]{Eqs.~(#1)--(#2)}
\newcommand{\MainFig}[1]{Figure~#1}
\newcommand{\MainTab}[1]{Table~#1}

\providecommand{\AlgPhase}[1]{\Statex \textit{\(\triangleright\) #1}}

\setcounter{section}{0}
\setcounter{figure}{0}
\setcounter{table}{0}
\setcounter{equation}{0}
\setcounter{algorithm}{0}
\renewcommand{\thefigure}{A\arabic{figure}}
\renewcommand{\thetable}{A\arabic{table}}
\renewcommand{\theequation}{A\arabic{equation}}
\renewcommand{\thealgorithm}{A\arabic{algorithm}}

\providecommand{\theHsection}{}
\providecommand{\theHsubsection}{}
\providecommand{\theHfigure}{}
\providecommand{\theHtable}{}
\providecommand{\theHequation}{}
\providecommand{\theHalgorithm}{}
\renewcommand{\theHsection}{supp.\arabic{section}}
\renewcommand{\theHsubsection}{supp.\arabic{section}.\arabic{subsection}}
\renewcommand{\theHfigure}{supp.\arabic{figure}}
\renewcommand{\theHtable}{supp.\arabic{table}}
\renewcommand{\theHequation}{supp.\arabic{equation}}
\renewcommand{\theHalgorithm}{supp.\arabic{algorithm}}

\input{supp_sections/01_additional_method}

\input{supp_sections/02_reproducibility}

\input{supp_sections/04_sensitivity_design}

\input{supp_sections/07_core_consolidation}

\input{supp_sections/08_limitations}

%% file: supp_sections/01_additional_method.tex
\section{Additional Method Details}
\label{sec:supp_method_details}

\subsection{Training Algorithm}
\label{sec:supp_training}

Algorithm~\ref{alg:ecrlora_training} summarizes the task-wise training
procedure of ECR-LoRA.
For task $t$, the trainable parameters $\Theta_t$ include the shared
candidate up-projections, the current residual adapter,
and the current classifier head.
Objectives requiring a previous core or historical residuals are omitted
for the first task.
\begin{algorithm}[H]
\caption{Task-wise training pipeline of ECR-LoRA}
\label{alg:ecrlora_training}
\footnotesize
\begin{algorithmic}[1]

\Require Tasks $\{\mathcal D_t\}_{t=1}^{T}$;
frozen backbone $f(\cdot;W)$;
branch sets $\mathcal B_c,\mathcal B_r$;
LoRA rank $r$

\Ensure Core $C_T$, residual bank $\mathcal R_{1:T}$,
and classifier heads $\mathcal G_{1:T}$

\State Initialize $A_{0,j}^{c}$ via QR and
$B_{0,j}^{c}\gets\mathbf 0$ for each $j\in\mathcal B_c$;
set $C_0\gets\mathbf 0$,
$\bar F^{\mathrm{mem}}_0\gets\mathbf 0$,
$\mathcal R\gets\varnothing$, and $\mathcal G\gets\varnothing$

\For{$t=1,\ldots,T$}

    \AlgPhase{Current-task initialization}

    \State Set $A_t^{\mathrm{new}}\gets A_{t-1}^{c}$
    and $B_t^{\mathrm{new}}\gets\mathbf 0$;
    freeze $A_t^{\mathrm{new}}$

    \State Initialize residual $R_t$
    and classifier head $g_t$

    \State Freeze $C_{t-1}$, $\mathcal R_{1:t-1}$,
    and $\mathcal G_{1:t-1}$

    \AlgPhase{Joint core--residual optimization}

    \For{each mini-batch $\mathcal B\subset\mathcal D_t$}

        \State Compute the shared-only feature $h_{\mathrm{sh}}$
        and full feature $h_t$

        \State Compute $\mathcal L_{\mathrm{CE}}^{(t)}$ and
        $\mathcal L_{\mathrm{sar}}^{(t)}$,
        where $\mathcal L_{\mathrm{sar}}^{(1)}=0$

        \State Construct weights from shared-only errors and compute
        $\mathcal L_{\mathrm{cer}}^{(t)}$ on the full path

        \If{$t>1$}
            \State Sample $R_p\in\mathcal R_{1:t-1}$ and compute
            $\mathcal L_{\mathrm{mix}}^{(t)}$
            using a residual-mixed feature
        \Else
            \State Set $\mathcal L_{\mathrm{mix}}^{(t)}\gets0$
        \EndIf

        \State Update $\Theta_t$ using the objective
        in Eq.~\eqref{eq:total_loss}

    \EndFor

    \AlgPhase{Fisher-guided core consolidation}

    \For{each shared branch $j\in\mathcal B_c$}

        \State Estimate normalized Fisher-inspired support
        $\bar F_{t,j}$ using four current-task
        mini-batches

        \State Compute $\eta_{t,j}$ using
        Eq.~\eqref{eq:eta};
        set $\eta_{t,j}=1$ if the previous Core
        is numerically zero

        \State Merge
        $M_{t,j}\gets C_{t-1,j}
        +\eta_{t,j}\hat\Delta_{t,j}^{\mathrm{new}}$
        and compute its SVD

        \State Refactorize $M_{t,j}$ into
        $B_{t,j}^{c}$ and $A_{t,j}^{c}$
        according to Eq.~\eqref{eq:core_update}

        \State Update the Fisher support memory by EMA

    \EndFor

    \State Prototype-replace and freeze $g_t$;
    append $R_t$ to $\mathcal R$
    and $g_t$ to $\mathcal G$

\EndFor

\State \Return $C_T$, $\mathcal R_{1:T}$,
and $\mathcal G_{1:T}$

\end{algorithmic}
\end{algorithm}
\subsection{Derivation of Core LoRA Evolution}
\label{sec:supp_core_derivation}

Shared-core evolution requires three related decisions:
which directions a current-task candidate should reuse, how strongly
the optimized candidate should be absorbed, and how to retain the
result under a fixed-rank budget.
We first show that the subspace-compatible objective measures the
candidate's squared distance to the output subspace of the previous
core. We then derive the Fisher-guided absorption coefficient from a
strictly convex precision-weighted surrogate. Finally, we show that the shared-factor merge remains
within the rank-$r$ budget and can be exactly
refactorized by SVD.

\paragraph{Notation.}
For a shared LoRA branch $j\in\mathcal{B}_{c}$, let
\begin{equation}
\begin{aligned}
C_{t-1,j}
&=
B^{c}_{t-1,j}A^{c}_{t-1,j},\\
\Delta^{\mathrm{new}}_{t,j}
&=
B^{\mathrm{new}}_{t,j}
A^{\mathrm{new}}_{t,j}.
\end{aligned}
\label{eq:supp_core_candidate}
\end{equation}
This follows the standard LoRA parameterization
\citep{Hu2022LoRA}.
For $t>1$, $A^{\mathrm{new}}_{t,j}$ is initialized from the
consolidated core and remains frozen, whereas
$B^{\mathrm{new}}_{t,j}$ is optimized.
The candidate after task-$t$ optimization is denoted by
$\widehat{\Delta}^{\mathrm{new}}_{t,j}$.

Let
\begin{equation}
q_j
=
\operatorname{rank}(C_{t-1,j})
\leq r.
\label{eq:supp_core_rank}
\end{equation}
The compact singular value decomposition is
\begin{equation}
C_{t-1,j}
=
U_{t-1,j}
\Sigma_{t-1,j}
V_{t-1,j}^{\top},
\label{eq:supp_core_svd}
\end{equation}
where
$U_{t-1,j}\in
\mathbb{R}^{d_{\mathrm{out}}\times q_j}$
and
$U_{t-1,j}^{\top}U_{t-1,j}=I_{q_j}$.
The columns of $U_{t-1,j}$ span the output subspace represented
by the previous core. Its orthogonal-complement projector is
\begin{equation}
P_{t-1,j}
=
I_{d_{\mathrm{out}}}
-
U_{t-1,j}U_{t-1,j}^{\top}.
\label{eq:supp_offcore_projector}
\end{equation}

\paragraph{Proposition A1 (Subspace-distance interpretation).}
For any matrix
$\Delta\in
\mathbb{R}^{d_{\mathrm{out}}\times d_{\mathrm{in}}}$,
\begin{equation}
\left\|
P_{t-1,j}\Delta
\right\|_F^2
=
\min_{Z}
\left\|
\Delta-U_{t-1,j}Z
\right\|_F^2,
\label{eq:supp_subspace_distance}
\end{equation}
where
$Z\in\mathbb{R}^{q_j\times d_{\mathrm{in}}}$.
The unique minimizer is
\begin{equation}
Z^\star
=
U_{t-1,j}^{\top}\Delta.
\label{eq:supp_subspace_minimizer}
\end{equation}

\begin{proof}
For any $Z$,
\begin{equation}
\begin{aligned}
\Delta-U_{t-1,j}Z
&=
P_{t-1,j}\Delta\\
&\quad+
U_{t-1,j}
\left(
U_{t-1,j}^{\top}\Delta-Z
\right).
\end{aligned}
\label{eq:supp_subspace_decomposition}
\end{equation}
The two terms are orthogonal because
$P_{t-1,j}U_{t-1,j}=0$. Hence,
\begin{equation}
\begin{aligned}
\left\|
\Delta-U_{t-1,j}Z
\right\|_F^2
&=
\left\|
P_{t-1,j}\Delta
\right\|_F^2\\
&\quad+
\left\|
U_{t-1,j}^{\top}\Delta-Z
\right\|_F^2.
\end{aligned}
\label{eq:supp_subspace_pythagorean}
\end{equation}
The second term is uniquely minimized at
$Z=U_{t-1,j}^{\top}\Delta$, which proves the result.
\end{proof}

The subspace-compatible objective from the main paper is
\begin{equation}
\mathcal{L}_{\mathrm{sar}}^{(t)}
=
\frac{1}{|\mathcal{B}_{c}|}
\sum_{j\in\mathcal{B}_{c}}
\left\|
P_{t-1,j}
\Delta^{\mathrm{new}}_{t,j}
\right\|_F^2.
\label{eq:supp_sar_loss}
\end{equation}
Proposition A1 shows that every summand is the squared distance from
the candidate to the output subspace of the previous core.
Thus, the loss encourages reuse of represented directions without
hard-constraining the candidate to that subspace.
For $t=1$, the term is omitted because no previous core is available.

\paragraph{Precision-weighted candidate absorption.}
Subspace-compatible learning determines the geometry of the candidate,
but not how much of it should enter the persistent core.
Let
$\bar F_{t,j}\geq0$
and
$\bar F^{\mathrm{mem}}_{t-1,j}\geq0$
denote the normalized current and historical support of branch $j$,
respectively.
In practice, we average squared gradients of the
mini-batch cross-entropy with respect to
$B_{t,j}^{\mathrm{new}}$ over four current-task
mini-batches and output rows, obtaining an
$r$-dimensional support vector. We normalize it by
its maximum entry and take its mean as $\bar F_{t,j}$. They provide a practical Fisher-like importance
approximation, following the use of Fisher information in continual
low-rank adaptation \citep{Zheng2026EWCLoRA}.

\paragraph{Proposition A2 (Precision-weighted absorption).}
Let $m_{t,j}$ denote the candidate increment absorbed into branch $j$.
For $\epsilon>0$, consider
\begin{equation}
\begin{aligned}
\Omega_{t,j}(m)
&=
\frac{
\bar F^{\mathrm{mem}}_{t-1,j}+\epsilon
}{2}
\|m\|_F^2\\
&\quad+
\frac{\bar F_{t,j}}{2}
\left\|
m-\widehat{\Delta}^{\mathrm{new}}_{t,j}
\right\|_F^2.
\end{aligned}
\label{eq:supp_absorption_objective}
\end{equation}
This objective is strictly convex and has the unique minimizer
\begin{equation}
m_{t,j}^{\star}
=
\eta_{t,j}
\widehat{\Delta}^{\mathrm{new}}_{t,j},
\label{eq:supp_absorbed_increment}
\end{equation}
where
\begin{equation}
\eta_{t,j}
=
\frac{\bar F_{t,j}}
{
\bar F^{\mathrm{mem}}_{t-1,j}
+
\bar F_{t,j}
+
\epsilon
}.
\label{eq:supp_absorption_coefficient}
\end{equation}

\begin{proof}
Differentiating Eq.~\eqref{eq:supp_absorption_objective}
with respect to $m$ gives
\begin{equation}
\begin{aligned}
\nabla_m\Omega_{t,j}
&=
\left(
\bar F^{\mathrm{mem}}_{t-1,j}
+
\bar F_{t,j}
+
\epsilon
\right)m\\
&\quad-
\bar F_{t,j}
\widehat{\Delta}^{\mathrm{new}}_{t,j}.
\end{aligned}
\label{eq:supp_absorption_gradient}
\end{equation}
Since
\[
\bar F^{\mathrm{mem}}_{t-1,j}
+
\bar F_{t,j}
+
\epsilon
>0,
\]
the quadratic objective is strictly convex.
Setting its gradient to zero gives
Eqs.~\eqref{eq:supp_absorbed_increment}--%
\eqref{eq:supp_absorption_coefficient}.
\end{proof}
The implementation evaluates this closed form directly rather than
running an additional optimization procedure.
Equation~\eqref{eq:supp_absorption_coefficient} corresponds to
Eq.~\eqref{eq:eta}.

\paragraph{Corollary A1 (Range and monotonicity).}
Define
\begin{equation}
D_{t,j}
=
\bar F^{\mathrm{mem}}_{t-1,j}
+
\bar F_{t,j}
+
\epsilon.
\label{eq:supp_eta_denominator}
\end{equation}
Then $0\leq\eta_{t,j}<1$, and
\begin{equation}
\begin{aligned}
\frac{\partial\eta_{t,j}}
{\partial\bar F_{t,j}}
&=
\frac{
\bar F^{\mathrm{mem}}_{t-1,j}+\epsilon
}{
D_{t,j}^{2}
}
\geq0,\\[2pt]
\frac{\partial\eta_{t,j}}
{\partial\bar F^{\mathrm{mem}}_{t-1,j}}
&=
-
\frac{\bar F_{t,j}}
{D_{t,j}^{2}}
\leq0.
\end{aligned}
\label{eq:supp_eta_monotonicity}
\end{equation}
Hence, stronger current-task support increases candidate absorption,
whereas stronger historical support makes consolidation more
conservative.

The historical support is maintained by an exponential moving average:
\begin{equation}
\bar F^{\mathrm{mem}}_{t,j}
=
\rho
\bar F^{\mathrm{mem}}_{t-1,j}
+
(1-\rho)\bar F_{t,j},
\qquad
0\leq\rho<1.
\label{eq:supp_fisher_memory}
\end{equation}
This stores a constant-size summary rather than separate support
statistics for every previous task.

\paragraph{Rank-preserving consolidation.}
After absorption, define
\begin{equation}
M_{t,j}
=
C_{t-1,j}
+
\eta_{t,j}
\widehat{\Delta}^{\mathrm{new}}_{t,j}.
\label{eq:supp_temporary_merge}
\end{equation}
The persistent core branch is
\begin{equation}
C_{t,j}
=
\Pi_r(M_{t,j}),
\label{eq:supp_rank_r_update}
\end{equation}
where $\Pi_r$ retains the largest $r$ singular components.
By the Eckart--Young--Mirsky theorem,
\begin{equation}
\Pi_r(M_{t,j})
=
\underset{\operatorname{rank}(X)\leq r}{\arg\min}
\;
\|M_{t,j}-X\|_F^2.
\label{eq:supp_best_low_rank}
\end{equation}
Since $A_{t,j}^{\mathrm{new}}=A_{t-1,j}^{c}$,
the merged update can be written as
$M_{t,j}=(B_{t-1,j}^{c}
+\eta_{t,j}B_{t,j}^{\mathrm{new}})A_{t-1,j}^{c}$,
which already has rank at most $r$.
Therefore, the approximation error in Eq.~(A19)
is zero, and SVD preserves the merged mapping
exactly in exact arithmetic.
Although direct factor accumulation would preserve
the same merged mapping, we use its SVD
$M_{t,j}=U_r\Sigma_rV_r^\top$
to obtain balanced Core factors
$B_{t,j}^{c}=U_r\Sigma_r^{1/2}$ and
$A_{t,j}^{c}=\Sigma_r^{1/2}V_r^\top$.
The resulting $A_{t,j}^{c}$ initializes
the next task's candidate.
Each shared-core branch retains storage complexity
$\mathcal{O}(r(d_{\mathrm{in}}+d_{\mathrm{out}}))$,
independent of the number of tasks.
The task-wise residual bank is stored separately and grows with the
task sequence.

\paragraph{Discussion.}
The derivation separates the three roles in shared-core evolution.
Subspace-compatible learning determines \emph{where} the candidate is
encouraged to update.
The precision-weighted coefficient determines \emph{how much} of the
optimized candidate is retained.
Rank-$r$ refactorization determines \emph{how} the consolidated
information is stored under a fixed budget.
The complete update is
\begin{equation}
C_{t,j}
=
\Pi_r
\left(
C_{t-1,j}
+
\eta_{t,j}
\widehat{\Delta}^{\mathrm{new}}_{t,j}
\right),
\label{eq:supp_complete_core_update}
\end{equation}
which corresponds to Eq.~\eqref{eq:core_update}.
The projector $P_{t-1,j}$ acts during candidate learning and does not
appear in the denominator of $\eta_{t,j}$, matching the implementation
used in the reported experiments.

\subsection{Properties of Entropy-Guided Core-Prior Calibration}
\label{sec:supp_core_prior_properties}

We next establish two properties of the calibration rule in
Eqs.~\eqref{eq:entropy}--\eqref{eq:prediction}: the normalized core uncertainty is bounded, and the
core prior preserves the within-expert class ranking.

For residual expert $s$, let
\begin{equation}
p^{c}_{s}(x)
=
\operatorname{softmax}
\left(
[z^{c}(x)]_{\mathcal Y_s}
\right)
\label{eq:supp_core_distribution}
\end{equation}
be the core-only distribution restricted to its class subset
$\mathcal Y_s$, where $|\mathcal Y_s|\geq2$.
The normalized uncertainty is
\begin{equation}
e_s(x)
=
\frac{H(p^{c}_{s}(x))}
{\log|\mathcal Y_s|}.
\label{eq:supp_normalized_entropy}
\end{equation}
Since the entropy of a distribution over $|\mathcal Y_s|$ classes
satisfies
\begin{equation}
0
\leq
H(p^{c}_{s}(x))
\leq
\log|\mathcal Y_s|,
\label{eq:supp_entropy_bound}
\end{equation}
we immediately obtain
\begin{equation}
0\leq e_s(x)\leq1.
\label{eq:supp_normalized_entropy_bound}
\end{equation}
Thus, the calibration applied to expert $s$ is bounded by
$[0,\beta_H]$.

Let
\begin{equation}
p_{s,c}(x)
=
\left[
\operatorname{softmax}(z_s(x))
\right]_c
\label{eq:supp_residual_probability}
\end{equation}
be the class score produced by residual expert $s$.
The calibrated score is
\begin{equation}
S_{s,c}(x)
=
p_{s,c}(x)-\beta_H e_s(x),
\qquad
c\in\mathcal Y_s.
\label{eq:supp_calibrated_score}
\end{equation}

\paragraph{Proposition A3 (Within-expert ranking invariance).}
For any two classes
$c_1,c_2\in\mathcal Y_s$,
\begin{equation}
S_{s,c_1}(x)-S_{s,c_2}(x)
=
p_{s,c_1}(x)-p_{s,c_2}(x).
\label{eq:supp_ranking_difference}
\end{equation}
Consequently,
\begin{equation}
p_{s,c_1}(x)>p_{s,c_2}(x)
\iff
S_{s,c_1}(x)>S_{s,c_2}(x).
\label{eq:supp_ranking_invariance}
\end{equation}

\begin{proof}
The entropy term $e_s(x)$ depends on the expert index $s$ but is constant
for all classes in $\mathcal Y_s$. Therefore,
\begin{align}
S_{s,c_1}(x)-S_{s,c_2}(x)
&=
\left[p_{s,c_1}(x)-\beta_H e_s(x)\right]
\nonumber\\
&\quad-
\left[p_{s,c_2}(x)-\beta_H e_s(x)\right]
\nonumber\\
&=
p_{s,c_1}(x)-p_{s,c_2}(x),
\end{align}
which proves the result.
\end{proof}

The core prior therefore does not replace the class discrimination learned
by each residual expert.
Instead, it applies an expert-level shift that only changes competition
across task-specific residual paths.
A low-entropy core prediction produces a smaller penalty, whereas an
uncertain core prediction suppresses the corresponding expert more
strongly.

%% file: supp_sections/02_reproducibility.tex
\section{Implementation Details and Reproducibility}
\label{sec:supp_reproducibility}

\subsection{Dataset and Task Splits}
\label{sec:supp_dataset_splits}

We follow the rehearsal-free class-incremental learning protocol used
in the main paper.
At each session, only samples from the current class subset are available
for training.
At inference, the model predicts over all classes observed so far without
task identities or stored exemplars.

CIFAR-100~\citep{Krizhevsky2009CIFAR},
ImageNet-R~\citep{Hendrycks2021ImageNetR}, and
ImageNet-A~\citep{Hendrycks2021ImageNetA}
are divided into 10 sessions.
DomainNet~\citep{Peng2019DomainNet} is divided into 5 sessions.
Table~\ref{tab:supp_dataset_splits} summarizes the resulting
class-incremental splits.

\begin{table}[t]
\centering
\caption{
Class-incremental benchmark configurations.
All sessions contain disjoint class subsets.
}
\label{tab:supp_dataset_splits}
\small
\setlength{\tabcolsep}{4.5pt}
\renewcommand{\arraystretch}{1.08}
\begin{tabular}{@{}lccc@{}}
\toprule
Dataset
& Classes
& Sessions
& Cls./session
\\
\midrule
CIFAR-100
& 100
& 10
& 10
\\
ImageNet-R
& 200
& 10
& 20
\\
ImageNet-A
& 200
& 10
& 20
\\
DomainNet
& 345
& 5
& 69
\\
\bottomrule
\end{tabular}
\end{table}

CIFAR-100 uses its standard 50,000/10,000 train--test split.
For ImageNet-R and ImageNet-A, we use fixed stratified 80/20 manifests,
containing 24,000/6,000 and 6,000/1,500 training/test images,
respectively.
The DomainNet split contains 338,804 training images and 84,702 test
images.
All fixed split files are included in the public code repository.

CIFAR-100 and DomainNet use fixed class orders.
For ImageNet-R and ImageNet-A, the class order is randomly permuted by
the training seed.
Within each seed, the same class order and data split are used for all
compared methods.

\subsection{Training Configuration}
\label{sec:supp_training_configuration}

All experiments use the frozen ViT-B/16 backbone and query/value LoRA
placement described in the main paper.
The default core/residual depth split is 6/6.
We use SGD with momentum $0.9$ and cosine annealing with a minimum
learning rate of zero.
A single learning rate is applied to all trainable parameters.
Dataset-specific configurations are summarized in
Table~\ref{tab:supp_training_config}.

\begin{table}[t]
\centering
\caption{
Dataset-specific hyperparameters for ECR-LoRA. All settings use SGD with
momentum 0.9, cosine annealing, and a 6/6 core--residual split.
``lr'' and ``wd'' denote the initial learning rate and weight decay;
$\lambda_{\mathrm{sar}}$, $\lambda_{\mathrm{cer}}$, and
$\lambda_{\mathrm{mix}}$ weight subspace-compatible learning, core-error
reweighting, and residual-mix consistency, respectively.
}
\label{tab:supp_training_config}
\setlength{\tabcolsep}{5pt}
\begin{tabular}{@{}lcccccccc@{}}
\toprule
Dataset & Batch & Epochs & Rank & lr & wd
& $\lambda_{\mathrm{sar}}$ & $\lambda_{\mathrm{cer}}$ & $\lambda_{\mathrm{mix}}$ \\
\midrule
CIFAR-100  & 128 & 30 & 10 & 0.03 & $1\times10^{-4}$ & 0.50 & 0.20 & 0.50 \\
DomainNet  & 128 & 15 & 30 & 0.04 & $1\times10^{-4}$ & 0.20 & 0.10 & 0.25 \\
ImageNet-R &  32 & 20 & 10 & 0.05 & $5\times10^{-4}$ & 0.20 & 0.20 & 0.50 \\
ImageNet-A &  32 & 25 & 10 & 0.05 & $5\times10^{-3}$ & 1.00 & 0.20 & 0.50 \\
\bottomrule
\end{tabular}
\end{table}
All reported ECR-LoRA results are averaged over three random seeds,
$\{0,1,2\}$.
Unless otherwise specified, the full model uses entropy-guided
core-prior inference with $\beta_H=4$.
The all-scan variant uses the same trained model without core-prior
calibration.
Remaining implementation constants and training switches are specified in the JSON configuration files provided in the public code repository.

\paragraph{Computing environment.}
Experiments were conducted on a Linux server equipped with two NVIDIA
A40 GPUs, while each individual run used a single GPU.
The reference software environment consists of Python 3.8.20,
PyTorch 1.11.0, CUDA runtime 11.3, torchvision 0.12.0, and
timm 0.6.7.
The complete dependency specification is included as
\texttt{environment.yaml} in the public code repository.

\subsection{Accuracy and Stability--Plasticity Metrics}
\label{sec:supp_stability_plasticity}

Let $A_{t,i}$ denote the classification accuracy on the class subset
introduced in session $i$ after training through session $t$, where
$1\leq i\leq t\leq T$.
The average accuracy after session $t$ is
\begin{equation}
A_t
=
\frac{1}{t}
\sum_{i=1}^{t} A_{t,i}.
\label{eq:supp_step_accuracy}
\end{equation}
Final and average accuracy are then defined as
\begin{equation}
\begin{aligned}
A_{\mathrm{Last}}
&=
A_T,
\\
A_{\mathrm{Avg}}
&=
\frac{1}{T}
\sum_{t=1}^{T} A_t.
\end{aligned}
\label{eq:supp_accuracy_metrics}
\end{equation}

Following EWC-LoRA~\citep{Zheng2026EWCLoRA}, we additionally report
normalized stability and plasticity.
For each non-final session $i$, let
\begin{equation}
A_i^{\max}
=
\max_{i\leq t<T} A_{t,i}
\label{eq:supp_peak_accuracy}
\end{equation}
denote its highest accuracy before the final evaluation.
Stability is defined as one minus the average normalized forgetting:
\begin{equation}
S
=
1-
\frac{1}{T-1}
\sum_{i=1}^{T-1}
\frac{
A_i^{\max}-A_{T,i}
}{
A_i^{\max}
}.
\label{eq:supp_stability}
\end{equation}
A higher $S$ indicates that the performance attained on previous
sessions is better preserved after learning the complete sequence.

Plasticity measures how well each new session is learned relative to
a task-specific reference:
\begin{equation}
P
=
\frac{1}{T}
\sum_{i=1}^{T}
\frac{
A_{i,i}
}{
A_{i,i}^{\mathrm{ref}}
}.
\label{eq:supp_plasticity}
\end{equation}
Here, $A_{i,i}$ is the accuracy on session $i$ immediately after
learning it, and $A_{i,i}^{\mathrm{ref}}$ is obtained by fine-tuning
the same backbone exclusively on session $i$.
A higher $P$ indicates stronger adaptation to newly introduced classes.
Following EWC-LoRA, we report both $S$ and $P$ after multiplying them
by 100.

%% file: supp_sections/04_sensitivity_design.tex
\section{Sensitivity and Design Analysis}

\label{sec:supp_sensitivity}

\subsection{LoRA Rank Sensitivity}
\label{sec:supp_rank_sensitivity}

ECR-LoRA uses a fixed LoRA rank for both the evolving shared core and
the task-specific residual adapters.
We evaluate
$r\in\{4,8,10,16,20,30\}$
on ImageNet-A and ImageNet-R while keeping the frozen backbone,
core--residual depth split, training objectives, and Core-prior
inference strategy unchanged.
The same rank is used by the shared core and all residual adapters
throughout the incremental sequence.
Results are averaged over three random seeds. In addition to accuracy, we report the number of trainable LoRA
parameters, the accumulated adapter storage after ten sessions, and the
Core-prior inference cost.
The trainable parameter count includes the evolving core and the
current task residual, whereas storage includes the consolidated shared
core and all ten stored task residuals.

\begin{table}[t]
\centering
\caption{LoRA rank sensitivity of ECR-LoRA on ImageNet-A and ImageNet-R.
Parameter counts are reported in millions (M).
Storage is reported in MiB (FP32, after ten sessions),
and computation is reported in GFLOPs for Core-prior inference
over ten residual experts.
Accuracy (\%) is reported as mean$\pm$standard deviation
over three seeds; $^\dagger$ denotes the default rank.
}
\label{tab:supp_rank_sensitivity_wide}
\small
\setlength{\tabcolsep}{4pt}
\renewcommand{\arraystretch}{1.12}
\begin{tabular*}{\textwidth}{
@{\extracolsep{\fill}}crrrcccc@{}
}
\toprule
&
\multicolumn{3}{c}{Capacity and computation}
&
\multicolumn{2}{c}{ImageNet-A}
&
\multicolumn{2}{c}{ImageNet-R}
\\
\cmidrule(lr){2-4}
\cmidrule(lr){5-6}
\cmidrule(lr){7-8}
Rank
& Params
& Storage
& GFLOPs
& $A_{\mathrm{Last}}\uparrow$
& $A_{\mathrm{Avg}}\uparrow$
& $A_{\mathrm{Last}}\uparrow$
& $A_{\mathrm{Avg}}\uparrow$
\\[2pt]
\midrule
4
& 0.147
& 3.09
& 205.49
& 62.93$\pm$0.59
& 71.29$\pm$0.75
& 79.88$\pm$0.29
& 84.82$\pm$0.95
\\
8
& 0.295
& 6.19
& 205.96
& 63.73$\pm$0.96
& 71.28$\pm$0.46
& 80.52$\pm$0.41
& 85.30$\pm$1.20
\\
10$^\dagger$
& 0.369
& 7.73
& 206.20
& \textbf{64.18$\pm$1.01}
& \textbf{71.95$\pm$0.94}
& 81.24$\pm$0.39
& 85.80$\pm$1.11
\\
16
& 0.590
& 12.38
& 206.92
& 63.51$\pm$1.29
& 71.82$\pm$0.92
& 81.18$\pm$0.44
& 85.79$\pm$1.26
\\
20
& 0.737
& 15.47
& 207.40
& 63.53$\pm$1.07
& 71.48$\pm$1.79
& 81.20$\pm$0.33
& 85.83$\pm$1.11
\\
30
& 1.106
& 23.20
& 208.60
& 63.38$\pm$1.19
& 70.97$\pm$1.13
& \textbf{81.35$\pm$0.50}
& \textbf{86.13$\pm$1.14}
\\
\bottomrule
\end{tabular*}
\end{table}

Table~\ref{tab:supp_rank_sensitivity_wide} shows that ECR-LoRA remains
stable across a broad range of LoRA ranks.
Across $r=4$ to $30$, the variation in $A_{\mathrm{Last}}$ is only
$1.25$ points on ImageNet-A and $1.47$ points on ImageNet-R.
The corresponding variation in $A_{\mathrm{Avg}}$ remains below
$1.0$ point on ImageNet-A and approximately $1.3$ points on
ImageNet-R.
Even the low-capacity $r=4$ configuration retains competitive
performance, indicating that the method does not rely on an unusually
large adaptation rank. Increasing the rank also does not produce a consistent monotonic
improvement.
The default $r=10$ obtains the best final and average accuracy on
ImageNet-A.
On ImageNet-R, $r=30$ improves over $r=10$ by only $0.11$ points in
$A_{\mathrm{Last}}$ and $0.33$ points in $A_{\mathrm{Avg}}$.
In contrast, the larger rank reduces ImageNet-A performance by
$0.80$ and $0.98$ points, respectively.
The preferred rank is therefore dataset dependent, and simply
increasing adapter capacity does not consistently improve continual
adaptation.

The capacity comparison further supports the use of $r=10$.
Increasing the rank from $10$ to $30$ triples the accumulated adapter
storage from $7.73$ MiB to $23.20$ MiB and increases the number of
trainable LoRA parameters from $0.369$M to $1.106$M.
Although the corresponding Core-prior inference cost grows by only
approximately $1.16\%$, the additional storage and trainable capacity
provide no consistent cross-dataset advantage.
We therefore select $r=10$ as a robust operating point that achieves
near-optimal performance while retaining a compact continual adapter
bank.

\subsection{Loss Weight Sensitivity}
\label{sec:supp_loss_sensitivity}

We examine the sensitivity of ECR-LoRA to the weights of the
core-error reweighting, subspace-alignment regularization, and
residual-mix consistency objectives, denoted by
$\lambda_{\mathrm{cer}}$, $\lambda_{\mathrm{sar}}$, and
$\lambda_{\mathrm{mix}}$, respectively.
Each coefficient is varied independently on 10-session ImageNet-R and
ImageNet-A, while the remaining coefficients and all other training
settings are kept fixed.
We report $A_{\mathrm{Last}}$ under both All-scan and Core-prior
inference, averaged over three random seeds.

\begin{figure}[t]
\centering
\includegraphics[width=0.98\textwidth]
{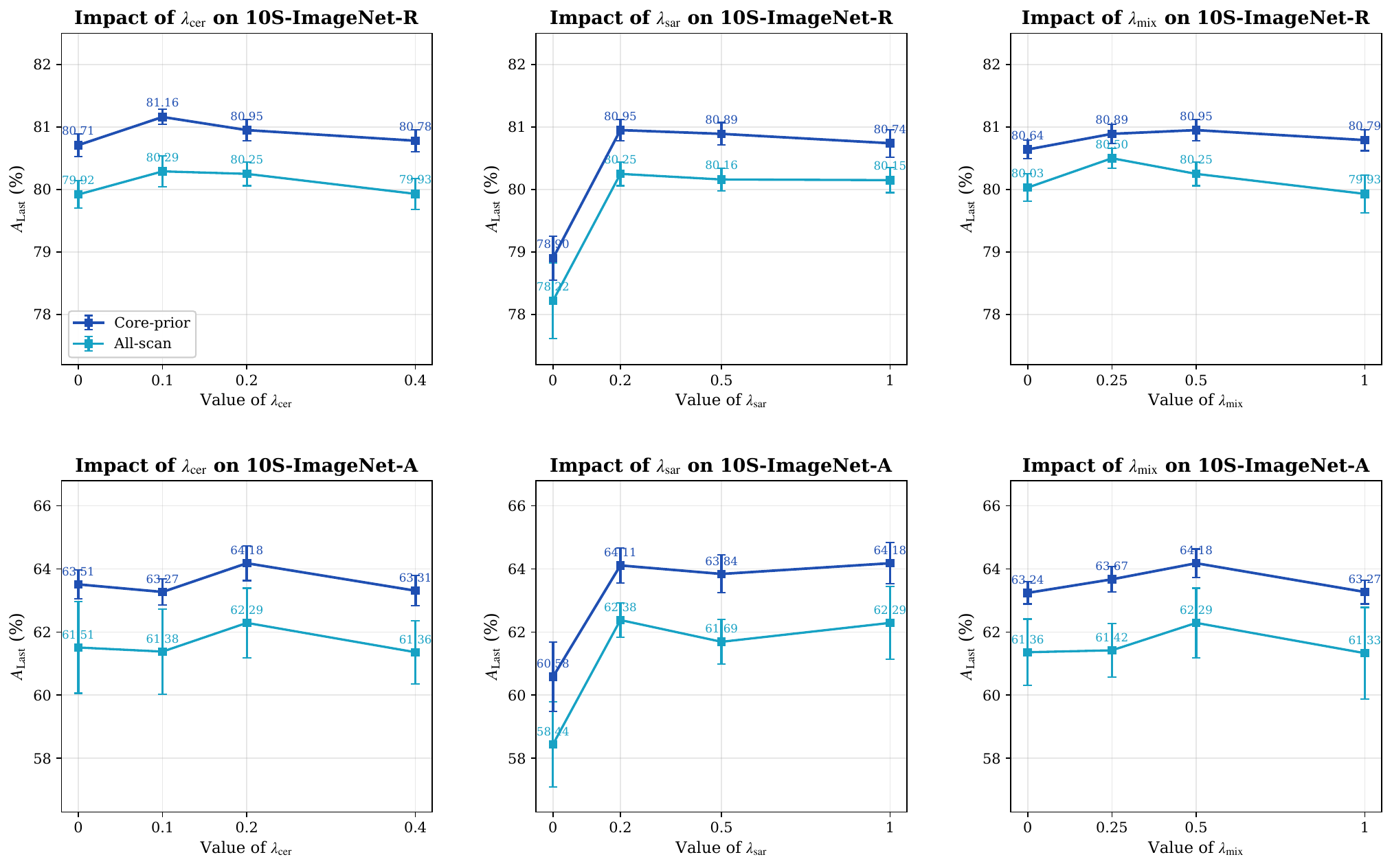}
\caption{
Sensitivity of ECR-LoRA to $\lambda_{\mathrm{cer}}$,
$\lambda_{\mathrm{sar}}$, and $\lambda_{\mathrm{mix}}$ on
10-session ImageNet-R and ImageNet-A.
Curves report $A_{\mathrm{Last}}$ under Core-prior and All-scan
inference, and error bars denote the standard deviation over three
random seeds.
}
\label{fig:supp_loss_sensitivity}
\end{figure}

Figure~\ref{fig:supp_loss_sensitivity} shows that the three objectives play complementary but different roles. Moderate values of $\lambda_{\mathrm{cer}}$ and $\lambda_{\mathrm{mix}}$ generally yield better performance, while larger weights may reduce the gains. Their effects are relatively modest compared with $\lambda_{\mathrm{sar}}$, although the sensitivity varies across datasets. This is consistent with their intended role in refining residual specialization rather than dominating the classification objective.

The effect of $\lambda_{\mathrm{sar}}$ is more pronounced. Removing subspace-alignment regularization reduces the best nonzero Core-prior result by $2.05$ points on ImageNet-R and $3.60$ points on ImageNet-A. The corresponding reductions under All-scan inference are $2.03$ and $3.94$ points. Once enabled, performance remains relatively stable across the tested nonzero weights, suggesting that subspace alignment is important for constraining core updates, while its exact strength is less critical. Core-prior consistently outperforms All-scan across all tested weights, indicating that its inference benefit is not limited to a particular coefficient setting. Overall, the selected coefficients lie in high-performing regions of the tested ranges.

%% file: supp_sections/07_core_consolidation.tex
\section{Additional Analysis}
\label{sec:supp_additional_analysis}

\subsection{Inference Cost Analysis}
\begin{table}[!t]
\centering
\caption{
Storage (MiB) and inference cost as the number of residual experts increases.
Overhead denotes the relative cost of Core-prior over All-scan.
Latency is reported as mean $\pm$ standard deviation over five
measurement repetitions.
}
\label{tab:supp_inference_cost}

\scriptsize
\setlength{\tabcolsep}{3.3pt}
\renewcommand{\arraystretch}{1.15}

\begin{tabular*}{\textwidth}{
@{\extracolsep{\fill}}rrrcccccc@{}
}
\toprule
& & &
\multicolumn{3}{c}{GFLOPs/sample} &
\multicolumn{3}{c}{Latency (ms/sample)}
\\
\cmidrule(lr){4-6}
\cmidrule(lr){7-9}

Sessions
& Residuals
& Storage
& All-scan
& Core-prior
& Overhead
& All-scan
& Core-prior
& Overhead
\\
\midrule

5  & 5  & 4.22  & 93.729  & 112.475 & 20.00\%
   & $59.69 \pm 0.28$  & $72.41 \pm 0.08$  & 21.32\% \\

10 & 10 & 7.73  & 187.458 & 206.203 & 10.00\%
   & $118.74 \pm 0.09$ & $132.61 \pm 0.19$ & 11.68\% \\

20 & 20 & 14.77 & 374.915 & 393.661 & 5.00\%
   & $238.75 \pm 0.19$ & $254.34 \pm 0.47$ & 6.53\% \\

\bottomrule
\end{tabular*}
\end{table}
\label{sec:supp_inference_cost}

We quantify the inference and storage costs associated with the growing
residual bank.
All measurements use the final ImageNet-R models on a single
NVIDIA A40 GPU in FP32 with batch size 1 and an input resolution of
$224\times224$.
GFLOPs are measured from the deployed forward path.
Latency excludes data loading and host-to-device transfer and is
reported over five repetitions, each containing 100 warm-up iterations
and 500 synchronized measurements.
Storage includes the consolidated shared core and all stored residual
adapters in FP32, while excluding the frozen backbone, classifiers,
optimizer states, and temporary training parameters.

Both inference strategies evaluate every stored residual expert.
Consequently, All-scan computation and latency grow approximately in
proportion to the number of sessions.
Increasing the residual bank from 5 to 20 experts raises the All-scan
cost from $93.729$ to $374.915$ GFLOPs and the measured latency from
$59.69$ to $238.75$ ms per sample.
The consolidated shared core remains fixed in size, while one
task-specific residual is retained after each session.
Adapter storage therefore grows from $4.22$ MiB at 5 sessions to
$14.77$ MiB at 20 sessions. Core-prior retains the full residual scan and adds one shared-core
calibration path rather than pruning residual experts.
Its absolute computational increment remains approximately
$18.75$ GFLOPs across the evaluated horizons.
The relative GFLOP overhead therefore decreases from $20.00\%$ at
5 sessions to $5.00\%$ at 20 sessions, while the measured latency
overhead decreases from $21.32\%$ to $6.53\%$. Thus, the calibration overhead becomes a progressively smaller
fraction of the total inference cost as the residual bank grows.
The approximately linear cost of evaluating all residual experts,
however, remains the primary scalability limitation of the current
task-agnostic inference.
\paragraph{Shared-prefix reuse.}
The measurements in Table A4 correspond to the
original inference implementation, where each
Residual expert executes a full backbone forward
pass. However, the first six transformer blocks
constitute a shared Core and produce identical
features for all experts. Their computation can
therefore be performed once and reused without
modifying the model parameters or predictions.

Let $C_{\mathrm{core}}$ and $C_{\mathrm{tail}}$
denote the computational costs of the shared
Core prefix and the expert-specific remaining
blocks, respectively. For $T$ Residual experts,
the backbone computation changes from
\begin{equation}
\begin{aligned}
C_{\mathrm{direct}}
&= T(C_{\mathrm{core}}+C_{\mathrm{tail}}),\\
C_{\mathrm{shared}}
&= C_{\mathrm{core}}+T C_{\mathrm{tail}}.
\end{aligned}
\end{equation}
The relative reduction is
\begin{equation}
\frac{C_{\mathrm{direct}}-C_{\mathrm{shared}}}
{C_{\mathrm{direct}}}
=
\frac{(T-1)C_{\mathrm{core}}}
{T(C_{\mathrm{core}}+C_{\mathrm{tail}})}
\approx \frac{T-1}{2T},
\end{equation}
where the approximation assumes comparable
computational costs for the two six-block stages.
Thus, shared-prefix reuse approximately reduces
the backbone computation from $2T$ to $T+1$
half-backbone passes.

Importantly, shared-prefix reuse eliminates only
the redundant Core computation. Each task-specific
Residual still requires a separate evaluation of
the remaining blocks, so All-scan inference
retains linear complexity in the number of tasks.
Core-prior introduces an additional calibration
evaluation but does not change this scaling. Compared with methods that merge task adapters
into a single inference backbone, ECR-LoRA
therefore incurs higher inference cost in exchange
for retaining separate task-specific feature paths.
Reducing this cost through sparse expert selection,
such as MoE-style routing, is a promising direction
for future work.

\subsection{Merge Strategy Comparison}
\label{sec:supp_merge_strategy}

\begin{table}[t]
\centering
\caption{
Comparison of shared-core consolidation strategies on ImageNet-A.
The default row uses the final branch-level Fisher configuration
reported in the main paper.
For CoMA and CoFiMA, the best result among
$w\in\{0.1,0.3,0.5\}$ is reported.
We show core-prior $A_{\mathrm{Last}}$ and $A_{\mathrm{Avg}}$ in
percentage as mean$\pm$standard deviation over three seeds.
}
\label{tab:supp_merge_strategy}
\scriptsize
\setlength{\tabcolsep}{2.7pt}
\renewcommand{\arraystretch}{1.08}
\begin{tabular}{@{}lccc@{}}
\toprule
Strategy
& Weighting level
& $A_{\mathrm{Last}}\uparrow$
& $A_{\mathrm{Avg}}\uparrow$
\\
\midrule
Default Fisher
& Branch-adaptive
& \textbf{64.18$\pm$1.01}
& \textbf{71.95$\pm$0.94}
\\

Uniform task average
& Task-count
& 63.09$\pm$0.32
& 71.23$\pm$0.52
\\

CoMA ($w=0.5$)
& Fixed scalar
& 63.62$\pm$0.55
& 71.34$\pm$0.46
\\

CoFiMA ($w=0.5$)
& Fisher-weighted
& 63.33$\pm$0.41
& 71.41$\pm$0.48
\\

Rank-wise Fisher
& Per-rank adaptive
& 63.09$\pm$0.44
& 70.95$\pm$0.63
\\
\bottomrule
\end{tabular}
\end{table}
We examine whether the performance of ECR-LoRA depends on the specific
form of shared-core consolidation.
All strategies use the same shared-core--residual architecture,
residual objectives, rank, and core-prior inference protocol.

The default method uses the adaptive branch-level Fisher coefficient
defined in Eq.~\eqref{eq:eta}.
We additionally compare it with uniform task averaging, CoMA and
CoFiMA~\citep{Marouf2024CoMA}, and a rank-wise Fisher variant.
Uniform averaging weights the current core proposal according to the
number of observed tasks.
CoMA uses a fixed averaging coefficient, whereas CoFiMA replaces the
fixed average with Fisher-weighted model averaging.
For CoMA and CoFiMA, we evaluate
$w\in\{0.1,0.3,0.5\}$ and report the strongest setting, $w=0.5$.
Rank-wise Fisher applies separate adaptive coefficients to individual
low-rank components instead of sharing one coefficient within each
LoRA branch.

The default branch-level Fisher strategy achieves the highest final and
average accuracy.
CoMA performs competitively with a fixed coefficient, but remains
$0.56$ points lower in $A_{\mathrm{Last}}$ and $0.61$ points lower in
$A_{\mathrm{Avg}}$.
CoFiMA improves slightly over uniform task averaging in
$A_{\mathrm{Avg}}$, but its finer Fisher-weighted averaging still does
not outperform the proposed branch-level rule. The rank-wise Fisher variant also provides no additional benefit,
despite using more granular importance estimates.
These results suggest that uniform averaging is insufficiently adaptive,
whereas component-level weighting may introduce unnecessary estimation
variation.
A single adaptive coefficient for each shared LoRA branch provides a
simpler and more reliable balance between current-task support and
historical core importance.
We therefore use branch-level Fisher consolidation in all main
experiments.

\subsection{Complementary Residual Diagnostics}
\label{sec:supp_residual_diagnostics}

We provide compact diagnostics of how complementary residual learning
changes the allocation and organization of task-specific knowledge.
All diagnostics are computed on ImageNet-A after the final session and
averaged over three seeds.

\paragraph{CER training-mass allocation.}
We define core-error samples as those misclassified by the shared-only
path,
$\mathcal I_{\mathrm{err}}
=
\{i:\widehat y_i^{\mathrm{sh}}\neq y_i\}$.
We measure their frequency in the diagnostic set and their contribution
to the CER-weighted classification objective:
\begin{equation}
\begin{aligned}
S_{\mathrm{sample}}
&=
\frac{|\mathcal I_{\mathrm{err}}|}{N},
\\[-1pt]
S_{\mathrm{mass}}
&=
\frac{
\sum_{i\in\mathcal I_{\mathrm{err}}}
\omega_i\ell_i
}{
\sum_{i=1}^{N}
\omega_i\ell_i
}.
\end{aligned}
\label{eq:supp_training_mass_scores}
\end{equation}
Here, $N$ is the number of diagnostic samples, $\ell_i$ is the
full-path cross-entropy loss, and $\omega_i$ is the CER weight defined
in Eq.~\eqref{eq:weight}.
Thus, $S_{\mathrm{sample}}$ measures how frequently the shared-only
path fails, whereas $S_{\mathrm{mass}}$ measures the fraction of the
weighted optimization objective contributed by these samples.
Comparing the two quantities reveals whether CER concentrates residual
learning on evidence that is not sufficiently captured by the shared
core.

\paragraph{Residual diagnostic scores.}
We use two complementary scores to characterize the resulting residual
bank.
For each task residual $s$ and residual LoRA branch $j$, let $Q_{s,j}$
be an orthonormal basis obtained by applying QR decomposition to the
column space of its LoRA-B matrix.
Let $\mathcal B_r$ denote the set of residual LoRA branches, and let
$\mathcal P=\{(s,p):1\leq s<p\leq T\}$ contain all unordered pairs of
stored task residuals.
Residual similarity is defined as
\begin{equation}
S_{\mathrm{sim}}
=
\frac{1}{
|\mathcal P|\,|\mathcal B_r|
}
\sum_{(s,p)\in\mathcal P}
\sum_{j\in\mathcal B_r}
\frac{
\left\|
Q_{s,j}^{\top}Q_{p,j}
\right\|_F^2
}{
r_{s,p,j}
},
\label{eq:supp_residual_similarity}
\end{equation}
where $r_{s,p,j}$ is the smaller effective rank of the two bases.
Each normalized overlap lies in $[0,1]$ and represents the mean squared
cosine between the two residual subspaces.
A lower $S_{\mathrm{sim}}$ therefore indicates that stored residuals
occupy more distinct task-specific adaptation directions.

We additionally measure how strongly the residual path changes
uncertain shared predictions.
Let $z^{\mathrm{sh}}(x)$ and $z^{\mathrm{full}}(x)$ denote the
shared-only and full-path logits over the evaluated class set.
The shared-only classification margin is
$m^{\mathrm{sh}}(x)
=
[z^{\mathrm{sh}}(x)]_y
-
\max_{c\neq y}[z^{\mathrm{sh}}(x)]_c$.
Let $\mathcal H$ contain the bottom $30\%$ of samples ranked by this
margin.
The residual correction size is
\begin{equation}
S_{\mathrm{corr}}
=
\frac{1}{|\mathcal H|}
\sum_{x\in\mathcal H}
\frac{
\left\|
z^{\mathrm{full}}(x)
-
z^{\mathrm{sh}}(x)
\right\|_2
}{
\sqrt{|\mathcal Y_{1:T}|}
}.
\label{eq:supp_residual_correction}
\end{equation}
The normalization by $\sqrt{|\mathcal Y_{1:T}|}$ converts the logit
distance into a root-mean-square change per observed class.
A lower $S_{\mathrm{corr}}$ indicates that residual adapters apply
smaller and more controlled modifications around difficult shared
predictions.
Because $S_{\mathrm{sim}}$ and $S_{\mathrm{corr}}$ quantify different
properties, their numerical values are compared only within the same
metric.

\begin{figure}[t]
    \centering
    \includegraphics[width=\columnwidth]
    {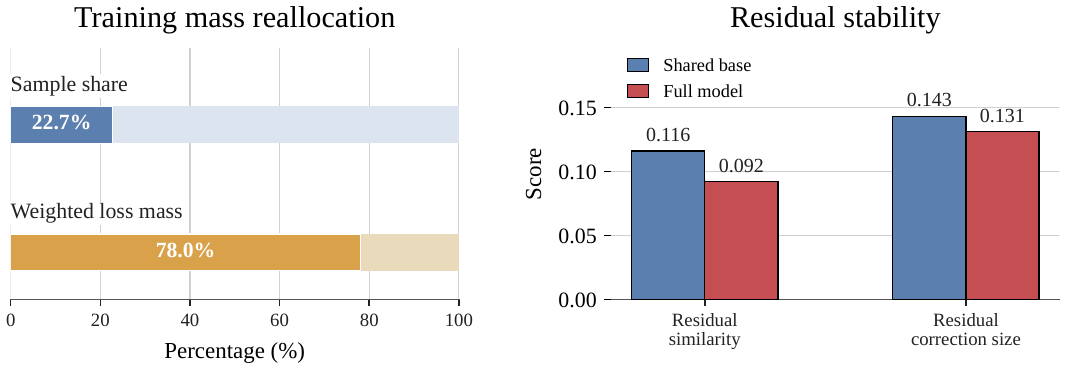}
    \caption{
    Complementary residual diagnostics on ImageNet-A.
    Left: core-error sample frequency and CER-weighted loss allocation.
    Right: residual similarity and hard-sample correction size for the
    shared-core base and the full model.
    Results are averaged over three seeds.
    }
    \label{fig:supp_mechanism}
\end{figure}
As shown in Figure~\ref{fig:supp_mechanism}, core-error samples
constitute only $22.7\%$ of the diagnostic set but contribute
$78.0\%$ of the CER-weighted classification mass.
CER therefore redirects residual optimization toward samples that
remain insufficiently explained by the shared representation, rather
than uniformly increasing the loss assigned to all samples.

Compared with the shared-core base, the full model reduces
$S_{\mathrm{sim}}$ from $0.116$ to $0.092$.
This result indicates clearer separation between the column subspaces
of different task residuals.
The full model also reduces $S_{\mathrm{corr}}$ from $0.143$ to
$0.131$ on low-margin samples, indicating less aggressive logit
modification around uncertain shared predictions.
Together with the performance gains reported in the main paper, these
results suggest that the learned residuals become more task-specific
without relying on increasingly large prediction perturbations.
Overall, the diagnostics support the intended asymmetric organization:
the shared core accumulates reusable knowledge, while the residual bank
preserves distinct and controlled task-local corrections.
\begin{table}[t]
\centering
\caption{
Matched CER/RMC controls on 10-session ImageNet-A and ImageNet-R.
Accuracy (\%) is reported as mean $\pm$ standard
deviation over three seeds.
All experiments were rerun on an NVIDIA L20
under matched settings.
Old-task accuracy is evaluated on previously
learned classes after the final session,
while new-task accuracy is averaged across sessions.
}
\label{tab:cer_rmc_controls}
\setlength{\tabcolsep}{3pt}
\renewcommand{\arraystretch}{0.92}

\resizebox{0.98\linewidth}{!}{%
\begin{tabular}{lcccccc}
\toprule
& \multicolumn{2}{c}{All-scan}
& \multicolumn{2}{c}{Core-prior}
& Old-task
& New-task \\
\cmidrule(lr){2-3}
\cmidrule(lr){4-5}
Variant
& $A_{\mathrm{Last}}$
& $A_{\mathrm{Avg}}$
& $A_{\mathrm{Last}}$
& $A_{\mathrm{Avg}}$
& Acc.
& Acc. \\
\midrule
\multicolumn{7}{l}{\textbf{ImageNet-A}} \\
ECR-LoRA (full)
& $61.33\pm1.37$
& $70.86\pm0.75$
& $63.49\pm0.41$
& $71.81\pm0.52$
& $61.94\pm1.23$
& $70.40\pm0.49$ \\

w/o CER
& $61.22\pm0.74$
& $70.35\pm0.75$
& $63.27\pm0.34$
& $71.50\pm0.35$
& $61.79\pm0.95$
& $69.46\pm0.31$ \\

Full-path weighting
& $61.31\pm1.36$
& $70.64\pm0.73$
& $63.93\pm1.43$
& $71.77\pm1.01$
& $61.71\pm1.28$
& $70.13\pm0.12$ \\

w/o RMC
& $61.33\pm1.63$
& $70.86\pm0.85$
& $63.27\pm0.67$
& $71.46\pm0.45$
& $61.75\pm1.63$
& $70.54\pm0.35$ \\

Norm-matched random
& $61.49\pm1.14$
& $70.61\pm0.84$
& $63.29\pm0.63$
& $71.53\pm0.58$
& $61.99\pm1.05$
& $70.33\pm0.46$ \\
\midrule
\multicolumn{7}{l}{\textbf{ImageNet-R}} \\
ECR-LoRA (full)
& $80.28\pm0.29$
& $85.17\pm0.75$
& $80.84\pm0.08$
& $85.55\pm0.73$
& $80.20\pm0.59$
& $85.53\pm0.33$ \\

w/o CER
& $80.14\pm0.30$
& $84.99\pm0.88$
& $80.91\pm0.10$
& $85.39\pm0.84$
& $80.05\pm0.68$
& $85.36\pm0.24$ \\

Full-path weighting
& $80.33\pm0.30$
& $85.12\pm0.81$
& $81.02\pm0.23$
& $85.62\pm0.79$
& $80.21\pm0.64$
& $85.65\pm0.38$ \\

w/o RMC
& $80.36\pm0.12$
& $85.27\pm0.79$
& $81.01\pm0.21$
& $85.71\pm0.75$
& $80.29\pm0.47$
& $85.61\pm0.22$ \\

Norm-matched random
& $80.32\pm0.58$
& $85.22\pm1.05$
& $80.78\pm0.34$
& $85.49\pm1.04$
& $80.18\pm0.82$
& $85.56\pm0.54$ \\

\bottomrule
\end{tabular}%
}
\end{table}

\begin{samepage}
\paragraph{Matched CER/RMC controls.}
We further examine the contributions of core-error
reweighting (CER) and residual-mix consistency (RMC)
using matched alternatives on 10-session ImageNet-A
and ImageNet-R.
For CER, we compare Core-derived example weighting
against omitting the weighted loss and deriving weights
from full-path predictions. In every case, the weighted
classification loss is evaluated on the full Core--Residual
path; CER does not restrict gradients to the Residual
parameters.
For RMC, we compare shifts induced by frozen historical
Residuals against omitting the consistency loss and using
norm-matched random feature perturbations. All settings
were rerun under the same protocol using three seeds
on an NVIDIA L20 GPU.

\end{samepage}

On ImageNet-A (Table~\ref{tab:cer_rmc_controls}),
removing CER reduces All-scan $A_{\mathrm{Avg}}$
from 70.86 to 70.35 and mean new-task accuracy
from 70.40 to 69.46. Full-path weighting performs
comparably, so these experiments do not establish
that Core-derived weighting is uniquely superior.
Removing RMC or replacing historical-Residual
shifts with norm-matched random perturbations
lowers Core-prior $A_{\mathrm{Avg}}$ from 71.81
to 71.46 or 71.53, respectively. The corresponding
changes in final accuracy are smaller than the
variation across seeds.
On ImageNet-R (Table~\ref{tab:cer_rmc_controls}),
differences between the full model and the matched
controls are within 0.2 percentage points across
the reported metrics.
Overall, CER and RMC serve distinct training
objectives: CER emphasizes examples insufficiently
explained by the Core, whereas RMC exposes the model
to historical-Residual variation. However, their
observed accuracy benefits are modest and
dataset-dependent.
These results characterize their complementary
training roles without implying disjoint gradient
updates or uniformly positive improvements across
all experimental settings.
\subsection{Robustness to Backbone Pretraining}

\label{sec:supp_pretraining_initializations}
\begin{table}[!t]
\centering
\caption{
Results on 10-session ImageNet-R with self-supervised ViT-B/16
initializations.
ECR-LoRA results
are averaged over three seeds.
Bold and underline indicate the best and second-best results under
each initialization.
A dash denotes an unreported result.
}
\label{tab:supp_pretraining_initializations}
\scriptsize
\setlength{\tabcolsep}{5pt}
\renewcommand{\arraystretch}{1.08}
\begin{tabular}{@{}lcc@{}}
\toprule
Method
& $A_{\mathrm{Last}}\uparrow$
& $A_{\mathrm{Avg}}\uparrow$
\\
\midrule

\multicolumn{3}{@{}l}{\textbf{DINO-1k}}
\\[-1pt]
\cmidrule(lr){1-3}
InfLoRA
& $68.31\pm0.28$
& $76.15\pm0.05$
\\
SD-LoRA
& $69.78\pm0.63$
& $75.45\pm0.35$
\\
ECR-LoRA (All-scan)
& $\underline{73.57\pm0.35}$
& $\underline{79.62\pm0.89}$
\\
ECR-LoRA
& $\mathbf{74.07\pm0.28}$
& $\mathbf{79.95\pm0.92}$
\\

\addlinespace[4pt]
\multicolumn{3}{@{}l}{\textbf{iBOT-1k}}
\\[-1pt]
\cmidrule(lr){1-3}
InfLoRA
& $71.84\pm0.09$
& $78.29\pm0.09$
\\
SD-LoRA
& --
& --
\\
ECR-LoRA (All-scan)
& $\underline{77.12\pm0.58}$
& $\underline{82.55\pm1.23}$
\\
ECR-LoRA
& $\mathbf{77.52\pm0.27}$
& $\mathbf{82.90\pm1.17}$
\\
\bottomrule
\end{tabular}
\end{table}
We investigate whether ECR-LoRA depends on the supervised
ImageNet-21K initialization adopted in the main experiments.
Specifically, we replace the frozen backbone with ViT-B/16 models
pretrained on ImageNet-1K using DINO~\citep{Caron2021DINO} and
iBOT~\citep{Zhou2022iBOT}.
The backbone architecture, 10-session ImageNet-R protocol,
core--residual split, LoRA rank, training objectives, and inference
settings remain unchanged.
Our results are averaged over three random seeds.

For reference, we include InfLoRA~\citep{Liang2024InfLoRA} and
SD-LoRA~\citep{Wu2025SDLora}, which are also compared in the main
paper. As shown in Table~\ref{tab:supp_pretraining_initializations},
ECR-LoRA remains effective under both self-supervised
initializations.
Core-prior consistently improves the corresponding All-scan model.
With DINO, it increases $A_{\mathrm{Last}}$ and
$A_{\mathrm{Avg}}$ by $0.50$ and $0.33$ points, respectively.
With iBOT, the corresponding improvements are $0.40$ and $0.35$
points.
These consistent gains indicate that the consolidated core continues
to provide useful expert-level evidence even when the frozen
representation is learned without supervised labels. Under DINO initialization, ECR-LoRA improves over SD-LoRA by
$4.29$ points in $A_{\mathrm{Last}}$ and $4.50$ points in
$A_{\mathrm{Avg}}$.
Compared with InfLoRA, it improves the two metrics by $5.76$ and
$3.80$ points under DINO, and by $5.68$ and $4.61$ points under
iBOT. Together with the consistent Core-prior gains, these results indicate
that the core--residual organization remains effective across
different self-supervised initializations, although the quality of the
frozen representation still influences the continual learning
trajectory.

\subsection{Applying Core-Prior Inference to CL-LoRA}
\label{app:cp_cllora}

To examine whether Core-prior (CP) calibration
is specific to ECR-LoRA, we apply the same
inference rule to CL-LoRA without modifying
its training procedure.

\paragraph{Implementation.}
CL-LoRA employs shared LoRA adapters in
blocks 1--6 and task-specific adapters in
blocks 7--12, with learnable block weights $w_s$.
To obtain the shared-only prediction, we
temporarily set the task-specific weights
to zero while retaining the pretrained
backbone and shared LoRA adapters.
The resulting feature is evaluated using
the stored classifier heads, producing
shared-only logits $z^{\mathrm{sh}}$ over
all seen classes.

For each seen task $s$, the corresponding
expert uses its original All-scan forward
path with the learned block weights to
produce logits $z_s$ over $\mathcal{Y}_s$.
We then apply the same calibration rule
as in Sec.~3.5:

\begin{equation*}
\begin{aligned}
e_s(x)
&=
\frac{
H\!\left(
\operatorname{softmax}
([z^{\mathrm{sh}}(x)]_{\mathcal{Y}_s})
\right)
}{
\log |\mathcal{Y}_s|
},\\
S_{s,c}(x)
&=
[\operatorname{softmax}(z_s(x))]_c
-\beta_H e_s(x).
\end{aligned}
\end{equation*}

The final prediction maximizes $S_{s,c}(x)$
over all seen tasks and their classes.
We retain $\beta_H=4$, the same entropy
normalization and within-task softmax,
and evaluate all experts without top-$k$
pruning. No calibration parameters are
retuned for CL-LoRA.

\paragraph{Experimental protocol.}
We rerun CL-LoRA and ECR-LoRA on NVIDIA L20
GPUs under matched experimental conditions.
Both methods use the same data splits and
class orders within each seed, with three
random seeds $\{0,1,2\}$.
We evaluate both methods with and without
CP after every session, reporting final
accuracy $A_{\mathrm{Last}}$ and average
accuracy $A_{\mathrm{Avg}}$ as
mean$\pm$standard deviation.
These matched L20 reruns are reported
separately from the original experiments.

\begin{table}[t]
\centering
\caption{
Matched comparison of CL-LoRA and ECR-LoRA
with and without Core-prior (CP) inference
on three 10-session benchmarks.
Results are from matched three-seed reruns
on NVIDIA L20 GPUs
(mean$\pm$standard deviation, \%).
Gain and difference rows report changes
in mean accuracy (percentage points).
}
\label{tab:cp_cllora}
\small
\setlength{\tabcolsep}{5pt}
\resizebox{\linewidth}{!}{%
\begin{tabular}{lcccccc}
\toprule
& \multicolumn{2}{c}{ImageNet-R}
& \multicolumn{2}{c}{ImageNet-A}
& \multicolumn{2}{c}{CIFAR-100} \\
\cmidrule(lr){2-3}
\cmidrule(lr){4-5}
\cmidrule(lr){6-7}
Method
& $A_{\mathrm{Last}}$
& $A_{\mathrm{Avg}}$
& $A_{\mathrm{Last}}$
& $A_{\mathrm{Avg}}$
& $A_{\mathrm{Last}}$
& $A_{\mathrm{Avg}}$ \\
\midrule

CL-LoRA (All-scan)
& $79.76\pm0.28$
& $84.74\pm0.97$
& $58.09\pm0.91$
& $67.97\pm0.77$
& $86.15\pm0.22$
& $91.53\pm0.21$ \\

CL-LoRA (+CP)
& $80.47\pm0.12$
& $85.13\pm1.00$
& $59.96\pm0.74$
& $68.60\pm0.41$
& $87.81\pm0.28$
& $92.28\pm0.21$ \\

ECR-LoRA (All-scan)
& $80.28\pm0.29$
& $85.17\pm0.75$
& $61.33\pm1.37$
& $70.86\pm0.75$
& $87.40\pm0.20$
& $92.13\pm0.21$ \\

\textbf{ECR-LoRA (+CP)}
& $\mathbf{80.84}\pm\mathbf{0.08}$
& $\mathbf{85.55}\pm\mathbf{0.73}$
& $\mathbf{63.49}\pm\mathbf{0.41}$
& $\mathbf{71.81}\pm\mathbf{0.52}$
& $\mathbf{89.25}\pm\mathbf{0.23}$
& $\mathbf{93.14}\pm\mathbf{0.17}$ \\

\midrule

CP gain on CL-LoRA
& $+0.71$
& $+0.39$
& $+1.87$
& $+0.63$
& $+1.66$
& $+0.75$ \\

CP gain on ECR-LoRA
& $+0.56$
& $+0.38$
& $+2.16$
& $+0.95$
& $+1.85$
& $+1.01$ \\

\midrule

ECR $-$ CL (All-scan)
& $+0.52$
& $+0.43$
& $+3.24$
& $+2.89$
& $+1.25$
& $+0.60$ \\

ECR $-$ CL (+CP)
& $+0.37$
& $+0.42$
& $+3.53$
& $+3.21$
& $+1.44$
& $+0.86$ \\

\bottomrule
\end{tabular}%
}
\end{table}

\paragraph{Results.}
As shown in Table~\ref{tab:cp_cllora},
CP improves both CL-LoRA and ECR-LoRA
across all three benchmarks.
For CL-LoRA, CP increases final accuracy
by 0.71, 1.87, and 1.66 percentage points
on ImageNet-R, ImageNet-A, and CIFAR-100,
respectively, with comparable gains
observed for ECR-LoRA.

When both methods use CP, ECR-LoRA
outperforms CL-LoRA by 0.37, 3.53,
and 1.44 points, respectively.
These results indicate that CP is
transferable to CL-LoRA, while
ECR-LoRA's performance advantages
cannot be explained solely by inference
calibration. The remaining margin
on ImageNet-R is modest.

%% file: supp_sections/08_limitations.tex
\section{Limitations and Future Directions}

Although ECR-LoRA improves knowledge reuse and task specialization,
its task-agnostic inference currently evaluates all stored residual
adapters, causing computation and latency to increase with the number
of tasks.
Future work may incorporate sparse mixture-of-experts routing,
adapter selection, and consolidation mechanisms to retain only a
compact set of informative residuals and activate a bounded number of
adapters for each input.
Such extensions could preserve task-specific capacity while keeping
the inference cost approximately constant as the continual sequence
grows.